\documentclass[10pt,journal,compsoc]{IEEEtran}
\usepackage[T1]{fontenc}
\usepackage{placeins}
\usepackage{amsmath,amssymb}
\usepackage{booktabs,graphicx}
\usepackage[nocompress]{cite}
\usepackage[hyphens]{url}
\usepackage[hidelinks]{hyperref}

\newcommand{\PaperCorrespondingAuthorMark}{%
  \thinspace\raisebox{0.4ex}{%
    \ifdefined\XeTeXversion
    \fi
    \large\usefont{U}{pzd}{m}{n}\symbol{41}%
    \ifdefined\XeTeXversion
    \fi}}



\newcommand{\PaperAuthorCai}{Peiliang Cai}
\newcommand{\PaperAuthorZhang}{Ze Zhang}
\newcommand{\PaperAuthorChen}{Zhiyuan Chen}
\newcommand{\PaperAuthorLiu}{Fangqing Liu}
\newcommand{\PaperAuthorZhuang}{Baoxiong Zhuang}
\newcommand{\PaperAuthorHuang}{Han Huang}
\newcommand{\PaperAuthorNames}{\PaperAuthorCai, \PaperAuthorZhang, \PaperAuthorChen, \PaperAuthorLiu, \PaperAuthorZhuang, \PaperAuthorHuang}

\newcommand{\PaperAuthors}{%
  \mbox{\PaperAuthorCai, \PaperAuthorZhang, \PaperAuthorChen, \PaperAuthorLiu,}\\%
  \mbox{\PaperAuthorZhuang, \PaperAuthorHuang\PaperCorrespondingAuthorMark, \IEEEmembership{Senior Member, IEEE}}%
  \IEEEcompsocitemizethanks{%
    \IEEEcompsocthanksitem P. Cai is with the School of Software Engineering,
    Sun Yat-sen University, Zhuhai, Guangdong 519082, China.\newline
    E-mail: \nolinkurl{caipliang3@mail2.sysu.edu.cn}.%
    \IEEEcompsocthanksitem Z. Zhang is with the School of Software Engineering,
    Sun Yat-sen University, Zhuhai, Guangdong 519082, China.\newline
    E-mail: \nolinkurl{zhangz29@mail2.sysu.edu.cn}.%
    \IEEEcompsocthanksitem Z. Chen (E-mail: \nolinkurl{kchen7154@gmail.com}).%
    \IEEEcompsocthanksitem F. Liu is with the School of Management,
    Guangdong University of Technology, Guangzhou 510520, China.\newline
    E-mail: \nolinkurl{peerfog@gdut.edu.cn}.%
    \IEEEcompsocthanksitem B. Zhuang is with the Department of General Surgery,
    Nanfang Hospital, Southern Medical University, Guangzhou, Guangdong 510515, China.\newline
    E-mail: \nolinkurl{zhuangbaoxiongnfyy@126.com}.%
    \IEEEcompsocthanksitem H. Huang (corresponding author) is with the School of Software Engineering,
    Sun Yat-sen University, Zhuhai, Guangdong 519082, China.\newline
    E-mail: \nolinkurl{huangh985@mail.sysu.edu.cn}.%
  }%
}

\title{Medical Image Sequence Augmentation Guided by Cross-Slice Structural Attention}
\author{\PaperAuthors}
\hypersetup{pdftitle={Medical Image Sequence Augmentation Guided by Cross-Slice Structural Attention},
  pdfauthor={\PaperAuthorNames}}

\begin{document}
\IEEEtitleabstractindextext{\begin{abstract}
Augmenting an ordered medical image sequence requires deciding where a structure can be deformed across slices and which of its possible variations to add to a training cohort. A visible displacement in one patient may have little effect on the variation of a feature across patients. We introduce Arc-guided Moment Feedback Augmentation (ArcMFA), which couples these decisions. Cross-slice structural attention selects corresponding arcs on region boundaries, internal interfaces and intensity transitions. Control points on the selected arcs jointly determine a local deformation on each slice, with neighboring displacements coupled by physical distance. For a single patient, a signed displacement specifies the desired change. For a labeled cohort, the generator measures a feature on each edited sequence and uses the discrepancy from the target within-class mean and variance to guide the next choice of site, direction and amplitude. Experiments on glioma grading examine whether the edits reach the classifier input, how closely the cohort approaches its targets, and whether the edits improve prediction on held-out patients. ArcMFA produced spatially coherent local deformations along corresponding structures in adjacent slices.
\end{abstract}
}
\maketitle

\section{Introduction}
\label{sec:introduction}
\IEEEPARstart{L}{esion} boundaries can be sharp on one slice, turn on the next, and disappear a few slices later. Moving a point on one such boundary changes its shape in a single plane. Extending the edit through a volume requires finding where the same boundary continues and where the displacement should taper. A second question arises when these edits are used for training. Two patients can undergo comparable displacements while the measured variation between them increases, decreases, or barely changes. Spatial correspondence and variation across patients therefore enter the augmentation problem at different scales.

Several approaches address one of these scales directly. Transformations learned from medical images can synthesize new examples with aligned annotations~\cite{zhao2019learned,chaitanya2021task}. The manifold heuristic optimization algorithm (MHOA) restricts a search to image contours and evaluates augmented images against class-level feature statistics~\cite{liu2026positive}. For an ordered sequence, a contour point is part of a structure that can be followed through several sections. For a cohort, the contribution of an edit depends both on its measured effect in the patient and on that patient's position in the class distribution. This dependence gives a concrete way to decide where to deform the next sequence.

We propose Arc-guided Moment Feedback Augmentation (ArcMFA). Its cross-slice structural attention selects a segment of a boundary, interface or intensity transition that can be matched across neighboring slices. The selected points constrain a joint displacement field, and the resulting change is remeasured on the output sequence. In cohort mode, the discrepancy between the current and target class moments specifies a desired change in one patient's descriptor. Responses to earlier edits guide the choice of the next site, direction and amplitude. The same deformation model also supports a signed physical request for a single patient.

We examine these mechanisms at three levels. We measure whether jointly displaced structures move as prescribed, compare feedback during generation with selection from a fixed pool, and test whether training with the resulting sequences helps classify held-out patients. The primary downstream evaluation uses conventional T2-weighted MRI for glioma grading, with separate training and testing within each of two cohorts~\cite{bartnik2026waw,calabrese2022ucsf}.

\section{Related Work}
\label{sec:related}
\paragraph*{Transformations for medical image augmentation}
A. Zhao \emph{et al.} learned distributions of spatial and appearance transformations from unlabeled scans, then applied sampled transformations to a labeled example for one-shot segmentation~\cite{zhao2019learned}. Chaitanya \emph{et al.} used a segmentation objective to train spatial and intensity transformations with labeled and unlabeled images~\cite{chaitanya2021task}. These approaches derive plausible variation from other images or from a downstream training loss. ArcMFA searches the structures present in the source sequence and measures how each proposed edit alters a specified patient-level descriptor.

\paragraph*{Anatomical constraints on local edits}
LesionLocator uses fields derived from lesion masks to simulate growth or shrinkage when training for longitudinal tracking~\cite{rokuss2025lesion}. BT-CAP deforms and rearranges annotated subcomponents within a tumor core for segmentation~\cite{tavallaii2026btcap}. Both approaches illustrate how annotations constrain the location of a change. In ArcMFA, several local structures can share one displacement field. Their measured motion on the resulting image determines whether the proposed change is eligible for the cohort.

\paragraph*{Using correspondence across slices}
Neighboring slices provide context for predicting glioma molecular markers in a 2.5D classifier~\cite{chakrabarty2023idh}. CSAM learns cross-slice attention weights on features inside a segmentation network~\cite{hung2024csam}. For small-target segmentation, L. Zhao \emph{et al.} assemble adjacent sections into three-channel examples and use target size to choose which examples to amplify~\cite{zhao2025small}. The latter augmentation supplies a published comparator for our experiments. In ArcMFA the correspondence acts at generation time. A matched arc determines where control points may lie, and their joint constraints limit how the deformation changes through the stack.

\paragraph*{Feature statistics as a search objective}
Liu \emph{et al.} introduced MHOA for image classification~\cite{liu2026positive}. The manifold hypothesis motivates their search around a sparse set of contour pixels, and statistics of a feature such as joint gray-level entropy guide augmentation. We adopt the idea of an explicit class-level feature target. Our unit of measurement is an entire patient sequence. A measured edit can replace the currently selected version for its patient, changing the class statistics. Its measured response is also available when generating the next proposal. This formulation makes it possible to compare the use of a class target during generation with its use only when choosing among previously generated candidates.

\section{Proposed Approach}
\label{sec:approach}
\begin{figure*}[!t]
\centering
\includegraphics[width=\textwidth]{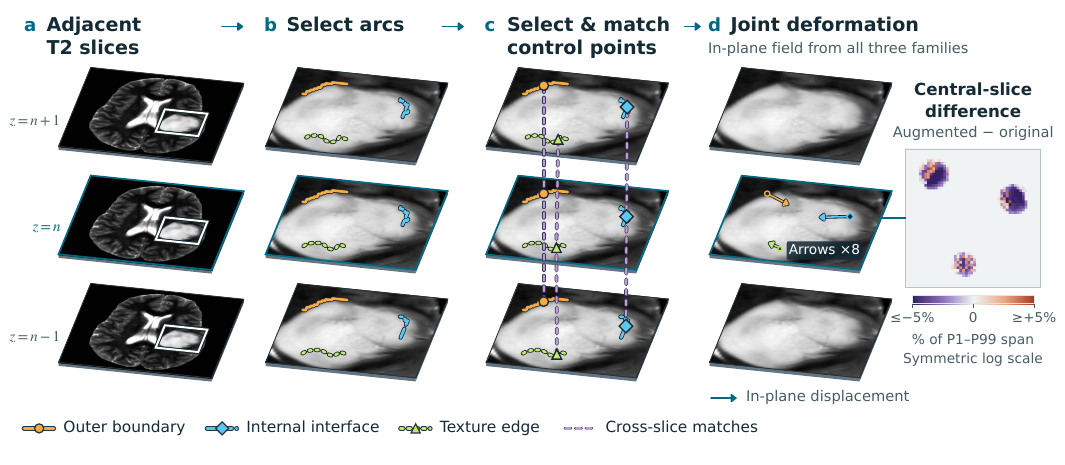}
\caption{Spatial overview of local T2WI sequence augmentation. (a) White boxes identify the same lesion region on three consecutive slices centered on slice $n$. (b) The selected arcs in this example follow the outer lesion boundary (orange), an internal compartment boundary (blue) and a texture edge (green). (c) Symbols mark active control points. Dashed lines link corresponding points across slices. (d) All controls on a slice jointly determine one in-plane displacement field. Arrows on the center slice are enlarged eightfold. The inset shows the center-slice signal difference (augmented minus original) as a percentage of the 1st-to-99th percentile range of nonzero intensities in the original T2 volume. Orange indicates brightening and purple darkening. MRI adapted from WAW-Glioma v3~\cite{bartnik2026waw} (CC BY 4.0).}
\label{fig:sequence-overview}
\end{figure*}

For patient $i$, let $I_i=(I_{i,z})$ be an ordered stack of parallel image planes at physical positions $s_z$, and let $M_i$ denote the spatially aligned annotation of the target region. A class label $y_i$ is available for cohort augmentation. The annotation and image contrast determine which arc families are observable in a particular application. A proposal $\theta_i$ specifies a contiguous window, a set of matched arcs, and the source positions and signed displacements of their controls. Outside its spatial support, the proposal leaves the sequence unchanged. Figure~\ref{fig:sequence-overview} illustrates this operation. For a single patient, the requested site, direction and physical displacement define the target. For a cohort, a feature measured on the rendered sequence guides the choice of subsequent proposals.

\subsection{Arc correspondence and joint deformation}
\label{sec:t2wi-multiline-method}
On each plane, candidate arcs may follow a region boundary, an annotated interface between regions, or an intensity transition within a region. Each arc carries its family, region identity and an orientation for measuring signed displacement. Neighboring arcs can be linked when their identities agree, their supports overlap under reciprocal geometric matching, and points maintain their order along the arc. Image evidence is assessed on the source sequence. Linking compatible arcs through the window defines a track. When a branch ends or has no reliable continuation, the track ends there. A candidate uses only tracks for which all requested features can be located.

Cross-slice structural attention is the selection of these tracks and of the sites on them that receive a displacement. For a selected arc, an ordered point on each matched section forms a control trajectory $a$ with sources $p_{a,z}$. Each arc first receives one trajectory. Additional trajectories, subject to the total budget, spacing and the capacity of each arc, cover the largest remaining arc intervals relative to their support radii. The admissible point configurations are linked across the window under arc-order and motion constraints. A signed vector $d_{a,z}$ specifies the requested in-plane displacement of each point. A taper in physical space brings the displacement to zero at the ends of the editing window.

\paragraph*{Coupling along a trajectory}
Let $h_{zk}=|s_z-s_k|$ be the physical separation of distinct planes. For radius $R>0$ and $[t]_+=\max(0,t)$, we use
\begin{equation}
\begin{aligned}
 w_{zk}&=[1-h_{zk}/R]_+^2,\\
 E_a(d)&=\sum_{\substack{z<k\\0<h_{zk}<R}}
 \frac{w_{zk}}{h_{zk}}\|d_{a,z}-d_{a,k}\|_2^2 .
\end{aligned}
\label{eq:t2wi-layer-coupling}
\end{equation}
The sum runs over matched sites of trajectory $a$. The source positions are also coupled using $w_{zk}\|p_{a,z}-p_{a,k}\|_2^2/h_{zk}^2$. Nearer sites therefore have a stronger direct influence. Distant sections may still be linked through intermediate matches. For a chain of matched neighboring planes from $i$ to $j$ with positive adjacent weights, weighted Cauchy--Schwarz gives
\begin{equation}
 \|d_{a,j}-d_{a,i}\|_2
 \leq \sqrt{E_a(d)}
 \left(\sum_{k=i}^{j-1}h_{k,k+1}/w_{k,k+1}\right)^{1/2}.
 \label{eq:local-bound}
\end{equation}
This bound permits the displacement to change along a curved structure while penalizing abrupt changes between nearby sections (supplementary Appendix~\ref*{supp-app:layer-coupling}).

\paragraph*{A common deformation field}
Let $b_{b,z}(x)$ be the localized moving-least-squares response at position $x$ to control $b$, including the spatial taper and the mask of permitted tissue~\cite{schaefer2006image}. With controls from all selected arcs in plane $z$, their prescribed vectors stacked in $D_z$ and their vector coefficients stacked in $C_z$, the interpolant satisfies
\begin{equation}
 \begin{aligned}
 u_z(x)&=\sum_b b_{b,z}(x)c_{b,z},\\
 H_z[a,b]&=b_{b,z}(p_{a,z}),\qquad H_zC_z=D_z .
 \end{aligned}
 \label{eq:t2wi-joint-system}
\end{equation}
An off-diagonal entry is the effect of one control at another control's source. Joint solution accounts for these interactions. Groups with zero cross-responses give separate blocks for fixed source locations. Their fields may still interact elsewhere, so the dense-field checks apply to the sum.

The resulting map is $\Phi(x,s_z)=(x+u_z(x),s_z)$. The admissible fields satisfy a bound on the in-plane displacement gradient, a bound on $\|u_{z+1}-u_z\|_\infty/h_{z,z+1}$, and the prescribed support and endpoint conditions. A sufficient condition for plane-wise invertibility is $\operatorname{Lip}(u_z)<1$. The interpolated stack then preserves slice order. The image and its annotations are transported from the original using the same inverse coordinates (supplementary Appendix~\ref*{supp-app:resampling}). Measurements along profiles fixed on the original arcs assess the direction and extent of change on this common output. A candidate is eligible when both the geometric conditions and the measurements for every requested feature are satisfied.

\subsection{From a sequence to a class objective}
\label{sec:patient-moments}
Let $j=0$ denote the original sequence and $j>0$ an eligible variant. A scalar descriptor $h_{ij}$ must be defined on the same region and scale across variants of a patient. We use a joint entropy descriptor. On each nonempty plane $k$, let $p_{ijk}(r,s)$ be the empirical distribution of the quantized intensity at each target-region center and a local average around that center. With $B$ bins per axis and $N_{ijk}$ region centers on the plane,
\begin{equation}
 \begin{aligned}
 H_{ijk}&=-\sum_{r,s}p_{ijk}(r,s)\log_2 p_{ijk}(r,s),\\
 h_{ij}&=\frac{\sum_k N_{ijk}H_{ijk}}{\sum_k N_{ijk}},
 \qquad 0\leq h_{ij}\leq 2\log_2 B .
 \end{aligned}
 \label{eq:slice-patient}
\end{equation}
The convention is $0\log 0=0$. Both intensity quantization and spatial correspondence are anchored to the original image. The sum covers the region in the full sequence, including planes outside the edited window. Thus each patient contributes one value, irrespective of the number of annotated slices.

For the $n$ patients in training class $y$, let $g_i=h_{ij(i)}$ denote the value for the presently selected version. Define the equal-patient mean $\mu=n^{-1}\sum_i g_i$ and population variance $V=n^{-1}\sum_i(g_i-\mu)^2$. Their original values are $\mu_0,V_0$. The target mean is $\mu_0$ and the target variance is $(1+\delta)V_0$. We minimize the discrepancy over eligible choices,
\begin{equation}
 \mathcal L_y(g)=\frac{(\mu-\mu_0)^2}{S}
          +\frac{[V-(1+\delta)V_0]^2}{S^2},
 \qquad S=V_0+\varepsilon ,
 \label{eq:mom}
\end{equation}
where $\varepsilon>0$ has the units of variance. These are soft targets. Realized means and variances can differ from the targets, and a relative variance gain is defined only for $V_0>0$. If $e_i=g_i-h_{i0}$ denotes an achieved change, then
\begin{equation}
 V(g)-V_0=2\operatorname{Cov}_y(h_{i0},e_i)+\operatorname{Var}_y(e_i).
 \label{eq:change}
\end{equation}
The covariance explains why a fixed individual dose cannot prescribe the gain across patients (supplementary Appendix~\ref*{supp-app:variance}).

\subsection{Feedback from the measured class discrepancy}
\label{sec:feedback}
Consider replacing only $g_i$ by $g_i+e$. The class moments then satisfy
\begin{equation}
 \mu'=\mu+e/n,\qquad
 V'=V+2(g_i-\mu)e/n+(n-1)e^2/n^2 .
 \label{eq:replace}
\end{equation}
For $n\ge2$, substituting these expressions in Eq.~\eqref{eq:mom} gives a quartic in $e$. We evaluate it at the feasible real stationary points and endpoints of $[-g_i,\,2\log_2 B-g_i]$, including zero as a candidate. The minimizer $e^\star$ gives the desired descriptor value $h_i^\star=g_i+e^\star$. Its physical attainability depends on the structures and deformations available to that patient.

An initial set of proposals supplies measurements for the feedback loop. To choose the next edit, let $q$ specify the arc families, window and positions under consideration. A previously measured proposal $t$ for that patient supplies a vector $a_t$ of signed doses and a response $h_{it}-h_{i0}$. Dose coordinates are expressed relative to their family-specific displacement scale and equal zero for an absent family. We estimate the local dose response by weighted ridge regression~\cite{hoerl1970ridge},
\begin{equation}
 \widehat\beta_q=\arg\min_b \sum_t w_{qt}
   (h_{it}-h_{i0}-a_t^\top b)^2+\lambda\|b\|_2^2,\quad \lambda>0 .
 \label{eq:response}
\end{equation}
The nonnegative weights increase with overlap of the requested families and decrease with separation between the two sites. We choose among feasible sites and signed doses by their predicted discrepancy from $h_i^\star$, accounting for previous failures and for sites and directions as yet little explored. Each chosen proposal is applied to the original sequence, checked on the resulting image and remeasured. This measured response informs subsequent proposals until the proposal budget is exhausted. Coordinate-wise selection on the measured eligible versions updates Eq.~\eqref{eq:mom}, with one equally weighted sequence per patient. A patient with no accepted edit contributes the original.

\begin{figure*}[t]
\centering
\includegraphics[width=.98\textwidth]{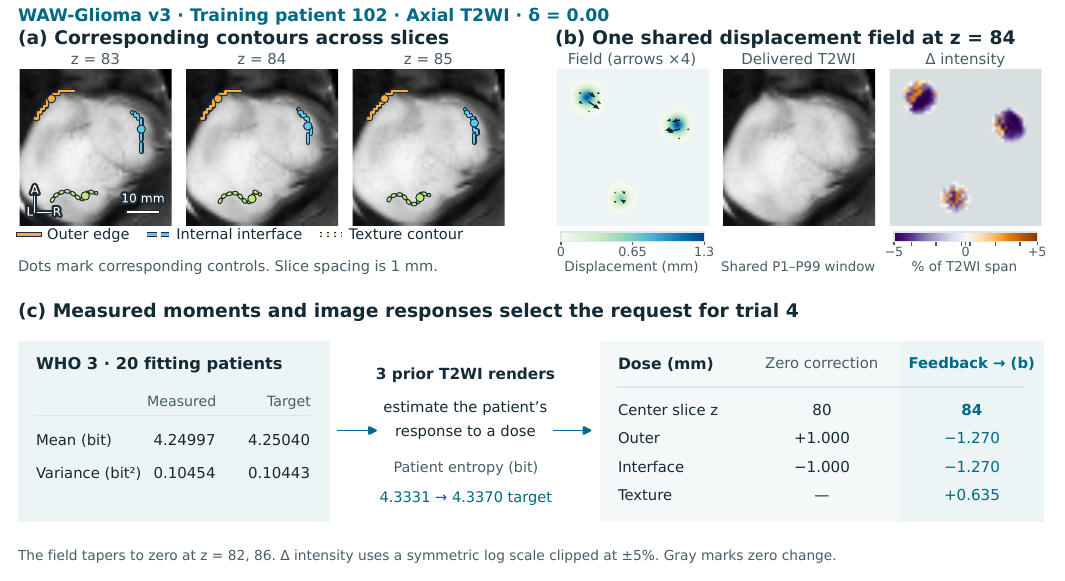}
\caption{Effect of class-moment feedback on a T2WI prescription. (a) The same three structures are followed across three consecutive registered T2 slices of fitting patient 102 (WAW-Glioma v3~\cite{bartnik2026waw}, CC BY 4.0). Colors show outer boundary, annotated interface and texture. Dots are active point locations. (b) The accepted joint field and the resampled T2 share the original coordinates. Field arrows are enlarged fourfold. The signed intensity difference is displayed as a percentage of the shared P1--P99 range, on a symmetric logarithmic scale clipped at $\pm5\%$. (c) In round four, measured responses and grade-3 moments at $\delta=0$ changed the proposed site from slice 80 to 84, the active families and the signed doses. The zero-correction column records the alternative request calculated from the same history. The prescription in the right-hand column produced the output in (b).}
\label{fig:t2-feedback}
\end{figure*}

Additional task-specific requirements can be expressed as eligibility conditions on the site, deformation or measurements that must be preserved. These conditions act before class-level selection. The objective concerns a scalar descriptor. Agreement of these moments alone cannot establish equality of the full image distributions or preservation of a clinical label.

\section{Experimental Design}
\label{sec:design}
We tested whether training with ArcMFA changes WHO grade prediction for a patient whose original T2 scan is available in full. We repeated the comparison in two cohorts. A shorter WAW input allowed us to vary when the generator uses class moments and which lines it may move. A separate set of measurements on training images tested whether the requested displacements and class moments were realized.

\subsection{Patients and reference grades}
WAW-Glioma v3 contains 192 patients and 156 preoperative examinations~\cite{bartnik2026waw}. We retained the patient assignments of an earlier grading study. Of its 152 records, two had duplicate contrast-enhanced T1 scans with conflicting grades and had been excluded before assignment. Of the 90 patients assigned to training, one had a conventional T2 volume with zero signal and was excluded from every grading arm. All 31 validation and 29 test patients had usable T2 scans. The WAW test patients had previously been studied with contrast-enhanced T1 and in the T2 window experiment.

UCSF-PDGM v5 supplied 501 preoperative and follow-up examinations~\cite{calabrese2022ucsf,calabreseucsfv5}. Removing six follow-ups left one baseline examination for each of 495 patients. Within each recorded grade, we sorted patient identifiers by a fixed hash and allocated patients to training, validation and testing in approximately 60:20:20 proportions. Each cohort supplied its own augmented training images, fitted models and held-out test patients. Table~\ref{tab:grading-patients} gives the independent patient counts for every split.

\begin{table}[!t]\centering
\caption{Patients available for grading after exclusions. A patient contributes to one split within a cohort.}
\label{tab:grading-patients}\footnotesize\setlength{\tabcolsep}{2.5pt}
\newcommand{\ArcSplitTraining}{Training}
\newcommand{\ArcSplitValidation}{Validation}
\newcommand{\ArcSplitTest}{Test}
\begin{tabular*}{\columnwidth}{@{\extracolsep{\fill}}llrrrr@{}}\toprule
Cohort & Split & Total & Grade 2 & Grade 3 & Grade 4\\\midrule
WAW & \ArcSplitTraining & 89 & 26 & 20 & 43 \\
 & \ArcSplitValidation & 31 & 9 & 7 & 15 \\
 & \ArcSplitTest & 29 & 8 & 6 & 15 \\\midrule
UCSF & \ArcSplitTraining & 297 & 34 & 25 & 238 \\
 & \ArcSplitValidation & 99 & 11 & 9 & 79 \\
 & \ArcSplitTest & 99 & 11 & 9 & 79 \\
 
\bottomrule
\end{tabular*}
\end{table}

We used the recorded patient-level WHO grade in each release as the reference standard~\cite{bartnik2026waw,calabreseucsfv5}. WAW masks identify necrotic core, FLAIR abnormality and enhancing tumor. UCSF labels distinguish nonenhancing or necrotic tissue, surrounding FLAIR abnormality and enhancing tumor. We used the published masks to localize the lesion for every classifier. An internal interface also required compartment annotations and a measurable T2 transition. Only T2 intensities entered the classifier. Augmentation followed patient assignment and used training patients exclusively~\cite{tejani2024claim}.

\subsection{Implementation for the T2-weighted imaging study}
\label{sec:instantiation}
On the coregistered axial T2 images we considered the external boundary of the principal lesion component, an interface between two annotated compartments, and an intensity contour within one compartment. Arc candidates were registered on the originals using local contrast and geometric correspondence. For each permitted family subset we considered up to three registered centers nearest their median slice position and checked whether the controls fit. Each candidate had a budget of three point trajectories. The respective caps for boundary, interface and texture were three, one and two. Ordered point configurations were selected across a five-slice window. On the 1-mm grid the through-plane radius was 5\,mm and the relative displacements were $(0,\tfrac12,1,\tfrac12,0)$. The nominal in-plane support radii were 6\,mm for boundary and interface and 5\,mm for texture.

All requested features were remeasured on the same output. The maximum control error was 0.025\,mm. Geometric acceptance required a Jacobian determinant of at least 0.24, an in-plane displacement-gradient spectral norm of at most 0.79, an adjacent-field slope of at most 0.95\,mm/mm and an inverse residual of at most 0.0005\,mm. At the center slice, both the median signed shift and at least half of the registered probes had to meet the visibility threshold, 0.25\,mm for annotated boundaries and 0.12\,mm for texture. Interface edits also required directed area transfer between the two labels, and texture edits required a reliable gray-level crossing. Other lesion components were protected. Intensity and labels were resampled by bilinear and nearest-neighbor interpolation, respectively.

For Eq.~\eqref{eq:slice-patient}, intensities were clipped using each patient's original nonzero T2 percentiles 1 and 99. The joint histogram used 16 bins per axis and the mean intensity of the eight in-plane neighbors. Thus $h$ lay in $[0,8]$ bits. We set $\varepsilon=10^{-12}$\,bit$^2$ in Eq.~\eqref{eq:mom} and $\lambda=0.15$ in Eq.~\eqref{eq:response}. The response weight was the Jaccard overlap of line families divided by $1+(\Delta s/4\,\mathrm{mm})^2+0.75|\Delta o|$, where $\Delta s$ is the center separation and $\Delta o$ is the difference in arc-offset indices. A signed offset step moved the nominal position by 0.18 times arc length divided by the number of points on that arc, subject to layout feasibility. Absolute center doses ranged from 0.62 to 1.27 times the reference displacement of 1.0\,mm for annotated boundaries or 0.5\,mm for texture. The cohort search shared three initial proposals across policies and allowed up to nine attempts per patient, including rejections. Accepted images inherited the recorded patient grade. No grade-specific clinical preservation rule was used in this study.

\subsection{Training images and patient-level inference}
The three comparator arms differed in the second image presented for each training patient. Every epoch paired the original T2 scan with (i) a repeat of the same scan, (ii) a view generated with the 2.5D augmentation of Zhao \emph{et al.}, or (iii) the version retained by ArcMFA with all three line families allowed. If ArcMFA found no acceptable edit, the patient contributed the original scan twice. The arms shared the patient order, number of exposures, network architecture and initialization for each seed.

For Zhao 2.5D, we adapted the small-lesion amplification experiment (Table~7, Method~4) from cavernous malformation segmentation to grading~\cite{zhao2025small}. We followed its six-view protocol. Eligible triplets contributed the original, horizontal and vertical flips, a crop, a flip followed by cropping, and a lesion-centered enlargement. A triplet shared one spatial transform across its three slices. Area thresholds were fitted on lesion-positive central slices of training patients on the published $480\times480$ grid. For each full-volume cohort the eligible center indices ranged from 1 to 153. We sampled the views within the same training exposure as the other arms.

The main classifier received all 155 axial slices of each released, coregistered volume at its 1-mm grid spacing. A shared 2D encoder with channel widths 16, 24, 40 and 64 mapped each triplet to one embedding. The first 51 triplets covered slices 0 through 152 in disjoint groups of three. The final triplet used slices $(152,153,154)$, so that slice 152 was shared and every real slice was represented. A 1D convolution across the 52 ordered embeddings, followed by mean and maximum pooling, yielded one probability vector per patient. The WAW window experiments used 16 disjoint triplets from 48 consecutive lesion-centered slices. The original lesion spanned more than 48 slices in 108/149 WAW patients, including 21/29 test patients.

In both views, the original whole-lesion box determined the in-plane field of view. We added 16\,mm of context per axis and sampled an $80\times80$ grid at a spacing of at least 1.25\,mm. Edited scans used the original patient's grid and intensity window. We weighted the training loss by inverse class frequency and optimized it with AdamW at a peak learning rate of $9\times10^{-4}$, weight decay of $10^{-3}$, three warm-up epochs and cosine decay. Each fit ran for 45 epochs with batches of up to 12 patients. For each arm, we averaged the probabilities from the final epoch at seeds 1703, 2909 and 4417 before assigning the most probable grade. Validation and test predictions used original scans and the same mask-based localization for every arm.

\subsection{Window ablations and target selection}
To isolate the point at which class moments enter the search, we compared three policies with the same limit of nine attempts per patient, including rejections. The displacement-only policy selected an eligible candidate by its visible displacement relative to each line's detection threshold. Fixed-pool selection used the same candidate images and minimized the class-moment loss in Eq.~\eqref{eq:mom} when choosing the final version. Full feedback also used the measured residual when proposing the next edit. For each request after the shared initial trials, we recorded the proposal that the same history would yield with the desired descriptor set to its current value.

For the line-family ablation, we evaluated all eight subsets of the outer lesion boundary, internal interface and within-compartment texture line. The empty subset repeated the original. Every nonempty subset used the same feedback policy and could retain an edit on any available subset of its permitted lines. For each family we compared the single-family policy with repeated originals, then compared the full policy with the pair omitting that family.

We chose between requested variance gains of $\delta=0$ and $\delta=0.10$ using five grade-stratified folds of the 89 WAW training patients in the 48-slice setting. Each fold estimated reference moments and comparator thresholds and generated edits using its own fitting patients. The prespecified rule selected the higher pooled out-of-fold macro recall, with ties resolved in favor of the smaller gain. The three-seed estimates were 48.80\% at zero gain and 46.24\% at $+10\%$. We therefore used zero requested gain for the final WAW comparisons and carried it forward to UCSF. WAW reused its selected native-grid edits for full-volume training. UCSF estimated its own reference moments and generated edits afresh on its 297 training patients. Validation measured performance at the fixed training epoch. The nine full-volume models at each site were locked before their joint test evaluation.

\subsection{Endpoints and paired uncertainty}
The primary endpoint was the mean of the three grade-specific recalls. If $c_g$ of $n_g$ patients with recorded grade $g$ were correctly classified, macro recall was $(1/3)\sum_{g=2}^{4}c_g/n_g$. We report both this endpoint and the grade-specific counts. The primary contrast at each site was ArcMFA minus Zhao in percentage points (pp). For each paired difference, we drew 5,000 bootstrap samples of patients within true grade, using the same sampled patients in both arms. We report the 2.5th and 97.5th percentiles of the differences, conditional on the fitted ensembles. The six line-family contrasts use pointwise intervals and were designated exploratory. Generator endpoints were measured on training scans and masks, including fixed-probe displacements, feature moments among patients of each grade and change in lesion volume.

\section{Results}
\label{sec:results}
\newcommand{\ArmOrig}{Repeated originals}
\newcommand{\ArmZhao}{Zhao 2.5D}
\newcommand{\ArmMainZhao}{Zhao 2.5D}
\newcommand{\ArmOurs}{\textbf{ArcMFA (ours)}}
\newcommand{\ArmMomentBlind}{Displacement only}
\newcommand{\ArmMomentPost}{Fixed-pool selection}
\newcommand{\GradeLineSingle}{Single family}
\newcommand{\GradeLinePair}{Two families}
\newcommand{\GradeOn}{\checkmark}
\newcommand{\GradeOff}{\textendash}
\newcommand{\ArmBlind}{Displacement only, all families}
\newcommand{\ArmPost}{Fixed-pool selection, all families}
\newcommand{\ArmFull}{\ArmOurs}
\newcommand{\ArmO}{Feedback, O}
\newcommand{\ArmI}{Feedback, I}
\newcommand{\ArmT}{Feedback, T}
\newcommand{\ArmOI}{Feedback, O+I}
\newcommand{\ArmOT}{Feedback, O+T}
\newcommand{\ArmIT}{Feedback, I+T}
\newcommand{\ConPrimary}{ArcMFA minus Zhao}
\newcommand{\ConOrig}{ArcMFA minus originals}
\newcommand{\ConPostBlind}{Post-selection minus displacement only}
\newcommand{\ConFbPost}{ArcMFA minus post-selection}
\newcommand{\ConO}{O minus original}
\newcommand{\ConI}{I minus original}
\newcommand{\ConT}{T minus original}
\newcommand{\ConNoO}{All minus I+T}
\newcommand{\ConNoI}{All minus O+T}
\newcommand{\ConNoT}{All minus O+I}

\subsection{Full-volume grading in two cohorts}
\label{sec:full-grading}
\begingroup
\newcommand{\WholeVolumeOriginal}{Repeated originals}
\newcommand{\WholeVolumeZhao}{Zhao 2.5D}
\newcommand{\WholeVolumeOurs}{\textbf{ArcMFA (ours)}}
\newcommand{\ArcCohort}[3]{\multicolumn{5}{@{}l}{\textbf{#1}\quad $#2$ test patients}\\}
\newcommand{\ArcVolumeRow}[6]{#1 & #2 & #4 & #5 & #6\\}
\newcommand{\ArcContrast}[3]{\multicolumn{5}{@{}l}{ArcMFA minus Zhao\quad $#1$ pp \enspace $[#2,#3]$}\\}
\begin{table}[!t]\centering
\caption{Grade prediction on original 155-slice test volumes. Each arm was fitted within its own cohort. Counts give correct predictions out of patients at each recorded WHO grade. Brackets give paired 95\% intervals for differences in macro recall. In the four grading tables, $\uparrow$ indicates that higher is better. Bold numbers mark the highest positive entry in each results column within a cohort, including ties. All-zero columns use plain type.}
\label{tab:whole-grades}\footnotesize\setlength{\tabcolsep}{2.5pt}
\begin{tabular*}{\columnwidth}{@{\extracolsep{\fill}}lrccc@{}}\toprule
 & & \multicolumn{3}{c}{Correct / total}\\
\cmidrule(lr){3-5}
Training images & \shortstack[r]{Macro recall\\(\%, $\uparrow$)} & WHO 2 & WHO 3 & WHO 4\\\midrule
\ArcCohort{WAW-Glioma}{29}{31}
\ArcVolumeRow{\WholeVolumeOriginal}{37.22}{37.78}{2/8}{0/6}{\textbf{13/15}}
\ArcVolumeRow{\WholeVolumeZhao}{37.22}{\textbf{41.48}}{2/8}{0/6}{\textbf{13/15}}
\ArcVolumeRow{\WholeVolumeOurs}{\textbf{41.39}}{40.00}{\textbf{3/8}}{0/6}{\textbf{13/15}}
\ArcContrast{+4.17}{0.00}{+12.50}
\midrule
\ArcCohort{UCSF-PDGM}{99}{99}
\ArcVolumeRow{\WholeVolumeOriginal}{\textbf{36.36}}{33.33}{\textbf{1/11}}{0/9}{\textbf{79/79}}
\ArcVolumeRow{\WholeVolumeZhao}{33.33}{\textbf{39.39}}{0/11}{0/9}{\textbf{79/79}}
\ArcVolumeRow{\WholeVolumeOurs}{\textbf{36.36}}{33.33}{\textbf{1/11}}{0/9}{\textbf{79/79}}
\ArcContrast{+3.03}{0.00}{+9.09}
 
\bottomrule\end{tabular*}
\end{table}
\endgroup

At each site, one additional correct grade-2 prediction accounted for the entire difference between ArcMFA and Zhao (Table~\ref{tab:whole-grades}). On WAW, ArcMFA correctly graded 3/8 patients at grade~2, compared with 2/8 for Zhao and repeated originals. All three arms identified the same 13/15 grade-4 patients and missed all six grade-3 patients. The paired difference from either comparator was $+4.17$~pp (95\% interval $[0.00,+12.50]$).

On UCSF, Zhao assigned grade~4 to all 99 test patients. This gave 79 correct predictions but a macro recall of only 33.33\%. ArcMFA and repeated originals each identified the same additional grade-2 patient. ArcMFA exceeded Zhao by $3.03$~pp ($[0.00,+9.09]$) and tied repeated originals ($0.00$~pp, $[0.00,0.00]$). The latter interval reflects identical correctness on every sampled patient. Neither center's three ensembles assigned grade~3 to any test patient. Both primary intervals included zero. Supplementary Tables~\ref*{supp-tab:sup-development-volume} and~\ref*{supp-tab:sup-whole-grades-seeds} give validation scores and seed-specific test results.

\subsection{Grading and ablations in 48-slice WAW windows}
\label{sec:window-grading}
\newcommand{\PrimaryDifference}{+6.39}
\newcommand{\PrimaryCILow}{-8.33}
\newcommand{\PrimaryCIHigh}{+21.11}

With the classifier restricted to 48 slices, ArcMFA achieved 53.89\% macro recall, Zhao 47.50\%, and repeated originals 43.33\% on the same 29 WAW test patients (Table~\ref{tab:t2grades}). Relative to Zhao, ArcMFA correctly graded one additional grade-2 and one additional grade-4 patient in net counts. All three ensembles missed every grade-3 patient. The primary difference was $\PrimaryDifference$~pp (95\% interval $[\PrimaryCILow,\PrimaryCIHigh]$). The difference from repeated originals was $+10.56$~pp ($[0.00,+23.06]$). Across the three matched seeds the ArcMFA-minus-Zhao differences were $-6.39$, $+5.00$ and $+6.39$~pp. The ranking therefore depended on the fit. Supplementary Table~\ref*{supp-tab:sup-development-window} gives the training out-of-fold and validation results for all 11 distinct policies.

\begingroup
\newcommand{\ArcPrimaryRow}[7]{#1 & #2 & #5 & #6 & #7\\}
\begin{table}[!t]\centering
\caption{Grade prediction on the 29 original WAW test scans using 48 consecutive slices. Counts refer to patients.}
\label{tab:t2grades}\footnotesize\setlength{\tabcolsep}{2.5pt}
\begin{tabular*}{\columnwidth}{@{\extracolsep{\fill}}lrccc@{}}\toprule
 & & \multicolumn{3}{c}{Correct / total}\\
\cmidrule(lr){3-5}
Training images & \shortstack[r]{Macro recall\\(\%, $\uparrow$)} & WHO 2 & WHO 3 & WHO 4\\\midrule
\ArcPrimaryRow{\ArmOrig}{43.33}{46.75}{43.70}{4/8}{0/6}{12/15}
\ArcPrimaryRow{\ArmMainZhao}{47.50}{46.86}{35.56}{5/8}{0/6}{12/15}
\ArcPrimaryRow{\ArmOurs}{\textbf{53.89}}{\textbf{48.80}}{\textbf{45.93}}{\textbf{6/8}}{0/6}{\textbf{13/15}}
 
\bottomrule\end{tabular*}
\end{table}
\endgroup

\subsubsection{Timing of class-moment feedback}
Selecting versions by their class moments from the same fixed pool raised the test point estimate from 41.11\% to 50.83\% ($+9.72$~pp, $[-2.22,+25.00]$). Allowing measured class discrepancies to guide subsequent proposals yielded a further $+3.06$~pp ($[-11.11,+16.94]$). The class-specific outcomes differed. Fixed-pool selection detected one of six grade-3 patients. Full feedback missed all six, while correctly identifying one additional grade-2 patient and two additional grade-4 patients in net counts (Table~\ref{tab:t2-moment-ablation}). Both intervals allow a loss as well as a gain in grading performance.

\begingroup
\newcommand{\ArcMomentRow}[7]{#1 & #2 & #3 & #4 & #7\\}
\begin{table}[!t]\centering
\caption{Timing of class-moment feedback on the WAW 48-slice test set. Check marks indicate that class moments are used to select a final image or propose a new edit. All arms allow the same families. The last column gives correct predictions out of six test patients with recorded WHO grade~3.}
\label{tab:t2-moment-ablation}\footnotesize\setlength{\tabcolsep}{2pt}
\begin{tabular*}{\columnwidth}{@{\extracolsep{\fill}}lccrc@{}}\toprule
 & \multicolumn{2}{c}{Use moments} & & \\
\cmidrule(lr){2-3}
Training policy & Select & Propose & \shortstack[r]{Macro recall\\(\%, $\uparrow$)} & \shortstack[c]{WHO 3\\correct / total}\\\midrule
\ArcMomentRow{\ArmMomentBlind}{\GradeOff}{\GradeOff}{41.11}{48.02}{43.70}{0/6}
\ArcMomentRow{\ArmMomentPost}{\GradeOn}{\GradeOff}{50.83}{48.41}{\textbf{46.67}}{\textbf{1/6}}
\ArcMomentRow{\ArmOurs}{\GradeOn}{\GradeOn}{\textbf{53.89}}{\textbf{48.80}}{45.93}{0/6}
 
\bottomrule\end{tabular*}
\end{table}
\endgroup

\subsubsection{Ablation of the three line families}
\begin{figure*}[t]\centering
\includegraphics[width=.94\textwidth]{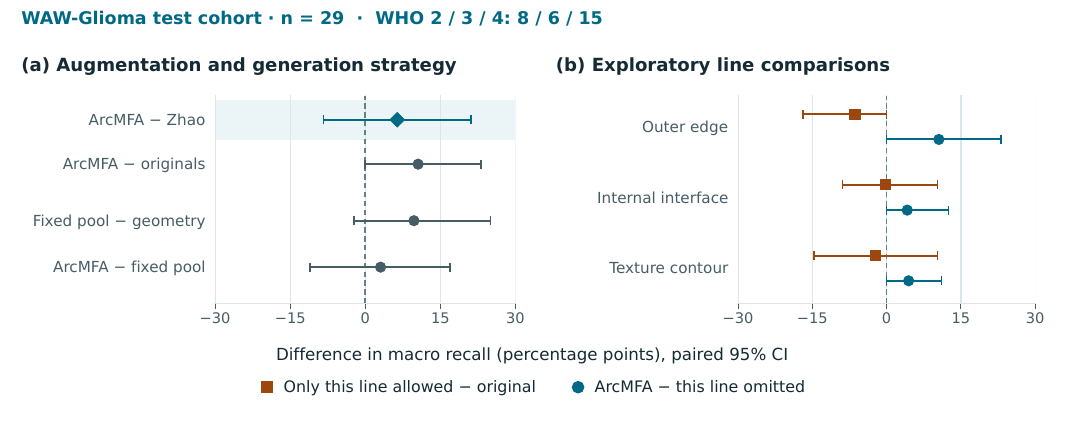}
\caption{Differences in macro recall on the same 29 WAW test patients using 48 slices. Positive values favor the first named condition. In (a), \emph{geometry} denotes displacement-only selection. Intervals are paired within true grade (8, 6 and 15 patients). Each family is compared first in isolation against repeated originals, then by adding it to the other two families.}
\label{fig:t2-contrasts}
\end{figure*}

The three single-family policies each scored below repeated originals on the test patients. Their differences in macro recall were $-6.39$~pp for the outer boundary, $-0.28$~pp for the internal interface and $-2.22$~pp for texture. When the other two families were already permitted, adding these respective families increased the point estimates by $10.56$, $4.17$ and $4.44$~pp (Table~\ref{tab:t2-line-ablation}). All six paired intervals included zero (Fig.~\ref{fig:t2-contrasts} and Supplementary Table~\ref*{supp-tab:sup-contrasts}). The outer-boundary/interface pair ranked first on validation (48.47\%, Supplementary Table~\ref*{supp-tab:sup-development-window}), and the policy allowing all three families ranked first on testing (53.89\%). A family had to be identifiable on the original scan and measurable after deformation to enter a retained image. Only 23/89 WAW training patients ultimately used all three families under the full policy. Supplementary Table~\ref*{supp-tab:sup-common-families} reports the eight policies on the same 47 out-of-fold patients with all three tracks present on the original scan.

\begingroup
\newcommand{\ArcLineRow}[7]{#1 & #2 & #3 & #4 & #5\\}
\begin{table}[!t]\centering
\caption{Allowed line families on the WAW 48-slice test set. O, I and T denote the outer boundary, internal interface and within-compartment texture line. Each nonempty configuration uses full feedback. All eight ensembles missed all six grade-3 patients.}
\label{tab:t2-line-ablation}\footnotesize\setlength{\tabcolsep}{2.5pt}
\begin{tabular*}{\columnwidth}{@{\extracolsep{\fill}}lcccr@{}}\toprule
 & \multicolumn{3}{c}{Allowed families}&\\
\cmidrule(lr){2-4}
Training policy & O & I & T & Macro recall (\%, $\uparrow$)\\\midrule
\ArcLineRow{\ArmOrig}{\GradeOff}{\GradeOff}{\GradeOff}{43.33}{46.75}{43.70}
\ArcLineRow{\GradeLineSingle}{\GradeOn}{\GradeOff}{\GradeOff}{36.94}{47.13}{45.93}
\ArcLineRow{}{\GradeOff}{\GradeOn}{\GradeOff}{43.06}{48.41}{33.33}
\ArcLineRow{}{\GradeOff}{\GradeOff}{\GradeOn}{41.11}{\textbf{49.70}}{39.26}
\ArcLineRow{\GradeLinePair}{\GradeOn}{\GradeOn}{\GradeOff}{49.44}{49.19}{\textbf{48.47}}
\ArcLineRow{}{\GradeOn}{\GradeOff}{\GradeOn}{49.72}{\textbf{49.70}}{43.70}
\ArcLineRow{}{\GradeOff}{\GradeOn}{\GradeOn}{43.33}{46.36}{37.04}
\ArcLineRow{\ArmOurs}{\GradeOn}{\GradeOn}{\GradeOn}{\textbf{53.89}}{48.80}{45.93}
 
\bottomrule\end{tabular*}
\end{table}
\endgroup

\subsection{Measurements on training images}
\label{sec:generator-evidence}
\subsubsection{Realized displacement under a fixed prescription}
\label{sec:t2wi-multiline-results}
We asked how often the measured features actually moved when the same patient window and control-point budget were used. Among 5,044 five-slice windows registered in the original WAW training allocation of 90 patients, 560 windows from 47 patients had all three required lines. We chose the window nearest the median eligible center for each patient, breaking ties toward the lower slice. Each comparison used that window, the same fixed probes and three control trajectories across the inner planes. The one-line prescription placed all three trajectories on the outer boundary. The two-line prescription placed one on the boundary and two on texture in every matched window. The three-line prescription used one per family.

At the center we requested 1.0\,mm outward at the boundary, 1.0\,mm from the lower- to the higher-numbered label at the interface and $\pm0.5$\,mm along the dark-to-bright texture normal. The adjacent planes received half the center dose and the two end planes stayed fixed. The two texture signs shared one boundary-only result per patient. This yielded 47 distinct boundary prescriptions and 94 each for the two- and three-line configurations.

\begin{table}[!t]\centering
\caption{Fixed-dose acceptance in 47 matched WAW training windows. Geometry and full acceptance count prescriptions. The last column counts patients with at least one fully accepted prescription.}
\label{tab:t2wi-multiline-pass}\footnotesize\setlength{\tabcolsep}{2pt}
\newcommand{\ArcOnlyBoundary}{Boundary}
\newcommand{\ArcBoundaryTexture}{Boundary, texture}
\newcommand{\ArcAllLines}{All three}
\begin{tabular*}{\columnwidth}{@{\extracolsep{\fill}}lrrr@{}}\toprule
Lines & Geometry & Full acceptance & Patients\\\midrule
\ArcOnlyBoundary & 43/47 & 43/47 & 43/47 \\
\ArcBoundaryTexture & 90/94 & 38/94 & 24/47 \\
\ArcAllLines & 86/94 & 32/94 & 20/47 \\
 
\bottomrule
\end{tabular*}
\end{table}

Of the 86 three-line prescriptions that passed geometry, 32 also passed the independent image measurements (Table~\ref{tab:t2wi-multiline-pass}). Texture was implicated in 40 of the 54 image rejections, the interface in 22 and the boundary in eight, with overlapping reasons. Adding the interface changed the allocation of controls and required a third measurable response. Of 94 matched directional comparisons, 28 passed both two- and three-line checks, ten passed only with two lines, four passed only with three and 52 failed both. Four three-line prescriptions from two patients had a cross-family response above $10^{-8}$ in magnitude at another family's control point. All four were rejected. The accepted cases establish simultaneous feature movement on the final images. Evidence for successful edits with direct interaction at the control points remains limited.

\begin{figure*}[t]\centering
\includegraphics[width=.96\textwidth]{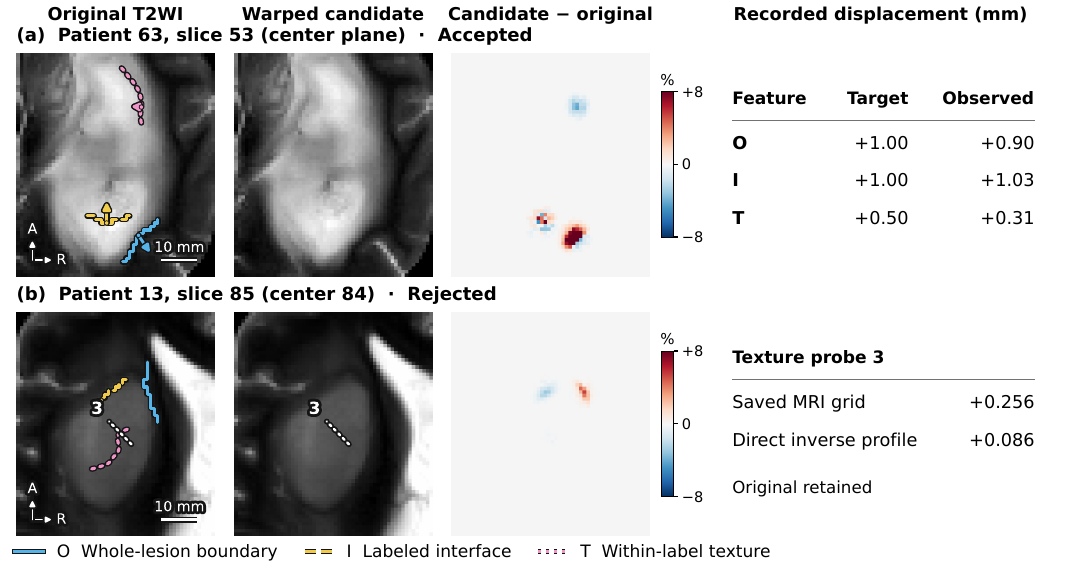}
\caption{Remeasuring the requested features on registered WAW T2 scans~\cite{bartnik2026waw}. (a) For patient 63, the original center-plane probes measured boundary, interface and texture displacements of $+0.90$, $+1.03$ and $+0.31$\,mm, respectively. (b) For patient 13 the texture probe on adjacent slice 85 (white dotted line) shifted $+0.256$\,mm on the rendered grid and $+0.086$\,mm under direct inverse sampling. The latter was below half the rendered value, so the original was retained. Arrows show prescribed vectors enlarged sixfold. R and A indicate right and anterior. Each row shares a scale and intensity window $[L,U]$, approximately $[473,3252]$ and $[201,1530]$ in arbitrary units. The displayed difference is $100(I_{\rm cand}-I_{\rm orig})/(U-L)$, clipped to $\pm8\%$.}
\label{fig:t2wi-multiline-cases}
\end{figure*}

Figure~\ref{fig:t2wi-multiline-cases} shows how an adjacent-slice measurement can reject an edit whose center slice reaches the requested landmarks. These acceptance rates apply to the fixed doses and the 47 selected windows. The grading analyses retained every eligible patient, including those who contributed an original fallback.

\subsubsection{Feedback decisions and within-grade moments}
At the selected zero-gain target, a retained edit changed the classifier input in 75/89 WAW training patients (23/26, 15/20 and 37/43 by grade) and 231/297 UCSF training patients (29/34, 22/25 and 180/238). The other 14 and 66 patients contributed repeated originals. Each retained edit changed three distinct axial slices in the full-volume inputs. In the WAW 48-slice view, 124/1,424 training triplets contained a changed voxel. At UCSF, 714 of 2,673 requests passed technical checks before one final version per patient was selected.

Across the two WAW target settings there were 1,068 requests after the shared initial attempts. In 969, a previously measured nonzero response and the class residual changed the requested site, direction or amplitude relative to the same-history proposal with zero target correction. Of those 969 changed requests, 321 passed technical checks. Figure~\ref{fig:t2-feedback} illustrates a retained example. This comparison measures a decision in the generator. Its downstream counterpart is the paired grading comparison with fixed-pool selection in Table~\ref{tab:t2-moment-ablation}.

\begin{table*}[t]\centering
\caption{Lesion-entropy moments measured on the 89 WAW training patients after full-feedback generation. Means are in bits and variances in bits squared. Each patient supplies one final version, including original fallbacks. The target mean is the original class mean at both settings.}
\label{tab:t2mom}\footnotesize\setlength{\tabcolsep}{4pt}
\begin{tabular*}{.90\textwidth}{@{\extracolsep{\fill}}lrrrrrrr@{}}\toprule
 &\multicolumn{2}{c}{Original scans}&\multicolumn{2}{c}{Target variance gain $0\%$}&\multicolumn{3}{c}{Target variance gain $+10\%$}\\
\cmidrule(lr){2-3}\cmidrule(lr){4-5}\cmidrule(lr){6-8}
WHO grade & Mean & Variance & Mean & Variance & Target variance & Mean & Variance\\\midrule
2 &3.94725&0.24457&3.94620&0.24488&0.26903&3.94437&0.24557\\
3 &4.25040&0.10443&4.25036&0.10442&0.11487&4.24962&0.10471\\
4 &3.98079&0.44896&3.98060&0.44890&0.49385&3.97905&0.45078\\
 
\bottomrule\end{tabular*}
\end{table*}

The WAW variance changes at the selected zero-gain target were $+0.128\%$, $-0.012\%$ and $-0.012\%$ for grades 2, 3 and 4, respectively (Table~\ref{tab:t2mom}). With a $+10\%$ gain requested, the same grades achieved only $+0.407\%$, $+0.271\%$ and $+0.407\%$. None reached the requested increase. Fixed-pool selection at the latter target produced $+0.691\%$, $+0.158\%$ and $+0.427\%$. Its joint mean--variance loss was smaller than full feedback in grades 2 and 4 and greater in grade~3. UCSF used only the zero-gain target. Its original variances in grade order were 0.293809, 0.413621 and 0.266878\,bit$^2$, compared with 0.293754, 0.413639 and 0.266880\,bit$^2$ after editing.

The WAW lesion-component volume, measured separately from the entropy loss, had a median paired change of zero and ranged from $-0.491\%$ to $+0.405\%$. Two grade-4 patients ended just outside the original class volume range. The changes in local anatomy and the near-constant class variances describe different spatial scales of the same training images.

\section{Discussion}
\label{sec:discussion}
One grade-2 patient accounts for 4.17 percentage points of macro recall on the WAW test set and 3.03 points on UCSF. Those increments explain the entire full-volume advantage over Zhao at the two sites. On UCSF, repeated originals found the same grade-2 patient. The WAW 48-slice comparison gave a larger point estimate and a paired interval spanning both loss and gain. This dependence on a few patients limits the evidence for better grading. A direct comparison of the two axial views would also need to account for their separately fitted classifiers and the shared WAW test patients.

\paragraph*{Patterns of grade-3 misclassification}
None of the six full-volume ensembles assigned grade~3 to a test patient. Among patients with recorded grade~3, ArcMFA assigned two of six at WAW to grade~2 and four to grade~4. It assigned all nine at UCSF to grade~4. Restricting the WAW input to 48 slices also gave weak separation of grade~3 from the other grades (AUROC 0.522, six positive and 23 negative patients). In five of the six missed cases, the highest predicted probability exceeded that of grade~3 by at least 32~pp. Fixed-pool selection recovered the sixth case, where the gap was only 3.25~pp. Supplementary Table~\ref*{supp-tab:sup-grade3-audit} gives the patient-level probabilities.

The WAW reference itself warrants attention. Across 149 patients, the structured grade and the grade written in the released integrated diagnosis disagreed in three records~\cite{bartnik2026waw}. One of the six grade-3 test patients had an integrated diagnosis specifying grade~4. The remaining five were recorded as grade~3 in both fields and all were missed. We scored the structured field throughout. Independent pathology review would be needed to resolve the discordant records.

WHO CNS5 grades tumors within entities and incorporates histological or molecular findings for some entities~\cite{louis2021cns}. The 20 WAW grade-3 training patients included 11 IDH-mutant astrocytomas, eight oligodendrogliomas and one pleomorphic xanthoastrocytoma. Eighteen had whole-lesion T2 entropy within the observed ranges of both grades~2 and~4. ArcMFA supplied a visible edit in 15 of these 20 training patients. It added appearances of the same patients while leaving the number of independent grade-3 examples at 20. Class weighting, a measurable change in T2 and near-preservation of within-grade entropy can all coexist with poor grade-3 discrimination. These data cannot apportion the errors among the single-sequence input, grades and entities represented, classifier or augmentation policy.

\paragraph*{Local deformation and whole-lesion measurements}
Fixed-probe checks showed that three tracked structures can move in one output, and the proposal replay located the requests that changed in response to measured class discrepancies. Yet the prescribed $+10\%$ gain in WAW entropy variance exceeded every achieved gain. Each retained edit affected three slices. The descriptor aggregated all lesion-containing slices, and the main classifier aggregated all 155. A small contribution from the edited region to the whole-lesion measurement is one plausible explanation. The class-moment loss also measures a single descriptor. Assessing the pathological plausibility of an edit would require independent clinical or radiological evidence.

The line ablations compared searchable families as they occurred in these patients. Changing the permitted families changed where edits were possible, how three controls were distributed and which image checks had to pass. Isolating the effect of cross-slice coupling would require a comparison matched on locations, doses and classifier inputs. The current replication estimates performance after retraining at each site with a released lesion mask for localization. Transfer of one frozen classifier across sites and localization from images alone remain open. The supplementary contrast-enhanced T1, prostate and rectal examples illustrate earlier task-specific feature checks. Extending the framework to another acquisition or clinical endpoint requires its own measurements and held-out patient evaluation.

\section{Conclusion}
\label{sec:conclusion}
ArcMFA uses structures that can be tracked across slices to prescribe local displacement and uses measured training-class moments to guide subsequent edits. Retained edits changed three real T2 slices in 75/89 WAW and 231/297 UCSF training patients. The requested $+10\%$ variance gain on WAW remained out of reach. In full-volume grading, ArcMFA gained one correctly classified grade-2 patient over Zhao at each site, matched repeated originals on UCSF and missed every grade-3 patient. These results support measurable sequence editing while leaving its contribution to patient grading uncertain.

\FloatBarrier
\section*{Acknowledgments}
The authors acknowledge the assistance of OpenAI Codex in searching for the literature and public datasets, running the experiments, and preparing the figures that report the experimental results. The tool also assisted with drafting and revising the experimental sections and the mathematical appendix.

\bibliographystyle{IEEEtran}
\bibliography{references}
\end{document}


\renewcommand{\thesection}{S\arabic{section}}
\renewcommand{\theequation}{S\arabic{equation}}
\renewcommand{\thefigure}{S\arabic{figure}}
\renewcommand{\thetable}{S\arabic{table}}
\maketitle

\noindent\hyperref[sup:full-volume]{Section~\ref*{sup:full-volume}} reports individual-seed results for the 155-slice main experiment. \hyperref[app:math]{Appendix~\ref*{app:math}} gives the imaging foundations, deformation geometry, and within-class statistics.

\section{Development Results for Patient Grading}
\label{sup:development}
\newcommand{\ArmOrig}{Repeated originals}
\newcommand{\ArmZhao}{Zhao 2.5D}
\newcommand{\ArmMainZhao}{Zhao 2.5D}
\newcommand{\ArmOurs}{\textbf{ArcMFA (ours)}}
\newcommand{\ArmMomentBlind}{Displacement only}
\newcommand{\ArmMomentPost}{Fixed-pool selection}
\newcommand{\GradeLineSingle}{Single family}
\newcommand{\GradeLinePair}{Two families}
\newcommand{\GradeOn}{\checkmark}
\newcommand{\GradeOff}{\textendash}
\newcommand{\ArmBlind}{Displacement only, all families}
\newcommand{\ArmPost}{Fixed-pool selection, all families}
\newcommand{\ArmFull}{\ArmOurs}
\newcommand{\ArmO}{Feedback, O}
\newcommand{\ArmI}{Feedback, I}
\newcommand{\ArmT}{Feedback, T}
\newcommand{\ArmOI}{Feedback, O+I}
\newcommand{\ArmOT}{Feedback, O+T}
\newcommand{\ArmIT}{Feedback, I+T}
\newcommand{\ConPrimary}{ArcMFA minus Zhao}
\newcommand{\ConOrig}{ArcMFA minus originals}
\newcommand{\ConPostBlind}{Post-selection minus displacement only}
\newcommand{\ConFbPost}{ArcMFA minus post-selection}
\newcommand{\ConO}{O minus original}
\newcommand{\ConI}{I minus original}
\newcommand{\ConT}{T minus original}
\newcommand{\ConNoO}{All minus I+T}
\newcommand{\ConNoI}{All minus O+T}
\newcommand{\ConNoT}{All minus O+I}

Patient assignment preceded augmentation in both cohorts. For the WAW 48-slice study, each out-of-fold estimate pools predictions on previously unseen members of the fitting set. The ArcMFA target was selected on those pooled predictions. The validation sets describe performance after refitting at the fixed epoch. The full-volume experiments used the selected target and trained three new models per policy at each site.

\begingroup
\newcommand{\WholeVolumeOriginal}{Repeated originals}
\newcommand{\WholeVolumeZhao}{Zhao 2.5D}
\newcommand{\WholeVolumeOurs}{\textbf{ArcMFA (ours)}}
\newcommand{\ArcCohort}[3]{\multicolumn{2}{@{}l}{\textbf{#1}\quad $#3$ validation patients}\\}
\newcommand{\ArcVolumeRow}[6]{#1 & #3\\}
\newcommand{\ArcContrast}[3]{}
\begin{table}[!t]\centering
\caption{Validation macro recall of the three-seed full-volume ensembles. Each site supplied its own training and validation patients. The same final epoch and decision rule were used on the test sets.}
\label{tab:sup-development-volume}\footnotesize
\begin{tabular*}{\columnwidth}{@{\extracolsep{\fill}}lr@{}}\toprule
Training images & Macro recall (\%)\\\midrule
\papertablerows{tables/view-whole}
\bottomrule\end{tabular*}
\end{table}
\endgroup

\begin{table*}[!t]\centering
\caption{All 11 WAW 48-slice policies. Out-of-fold (OOF) and validation columns report macro recall for separate patient splits. The test columns repeat the locked patient-level endpoints alongside the development estimates. O denotes the outer boundary, I the internal interface and T the within-compartment texture line. The O+I policy had the highest validation macro recall. ArcMFA had the highest test macro recall.}
\label{tab:sup-development-window}\footnotesize\setlength{\tabcolsep}{3pt}
\begin{tabular*}{.92\textwidth}{@{\extracolsep{\fill}}lrrrccc@{}}\toprule
 &\multicolumn{3}{c}{Macro recall (\%)}&\multicolumn{3}{c}{Test correct / total}\\
\cmidrule(lr){2-4}\cmidrule(lr){5-7}
Training policy & OOF ($n=89$) & Validation ($n=31$) & Test ($n=29$) & WHO 2 & WHO 3 & WHO 4\\\midrule
\papertablerows{tables/rows-performance}
\bottomrule\end{tabular*}
\end{table*}

\section{WAW 48-Slice Grading Protocol and Window Ablations}
\label{sup:grading}
The WAW window study used 89 fitting, 31 validation and 29 internal test patients. The five fitting folds held out 18, 18, 18, 18 and 17 patients, with four grade-3 patients in each. Each fold separately computed its feature references and Zhao thresholds, generated training images and fitted its own classifiers. Patients without an accepted edit contributed their original scan as the paired version. Arc-guided Moment Feedback Augmentation (ArcMFA) designates the full feedback policy with all three families permitted. The grader averaged the three seed-level probabilities for a patient before predicting a grade.

\paragraph*{Target selection}
At $\delta=0$ the five-fold three-seed ensemble correctly classified 13/26, 3/20 and 35/43 original training patients in grades 2, 3 and 4, respectively (macro recall 48.80\%). At $\delta=0.10$ the respective counts were 13/26, 1/20 and 36/43 (46.24\%). Selection fixed $\delta=0$ for all final comparisons. A single-seed pipeline check on the 31 validation patients had yielded 39.58\% and 41.80\% at the two targets, respectively. The prespecified choice used the three-seed out-of-fold result. In the 89-patient refit, 75 patients contributed a visibly edited classifier input at the selected zero gain and 70 did so at the requested $+10\%$ gain.

\paragraph*{Classifier sampling and comparator eligibility}
Original T2 normalization was shared within patient. The whole-lesion region used for classifier cropping was fixed on the original scan. The prose and the ablation table of Zhao \emph{et al.} give different descriptions of the constituent methods. We used the six views reported for the experiment and the regular transforms and crop bounds in the authors\textquoteright{} implementation. Eligible triplets received the four regular transformations and one center enlargement plus the original. All three channels in an eligible window shared the transform. In the full fit the paper-derived area thresholds on its $480\times480$ grid were $N_1=5{,}625$ and $N_2=2{,}916$ pixels. Of 1,424 fitting triplets, 332 from 56 of the 89 patients were eligible. Thresholds were refit for each internal split. Compared with Zhao, our algorithm can use compartment annotations and its local edits may occupy a smaller portion of the common classifier view~\cite{zhao2025small}.

\paragraph*{Seed and patient variability}
Table~\ref{tab:sup-seeds} gives individual-seed test results. Table~\ref{tab:sup-confusions} gives all patient confusion matrices. Each patient appears once per arm. In grade~3 there are only six test patients. A change of one correct grade-3 prediction changes macro recall by $100/(3\cdot6)=5.56$ percentage points if the other grades are unchanged.

\begin{table}[t]\centering
\caption{Internal test macro recall (\%) at each matched seed. The main analysis averages probabilities before assigning a grade.}
\label{tab:sup-seeds}\footnotesize\setlength{\tabcolsep}{3pt}
\begin{tabular}{@{}lrrr@{}}\toprule
Training arm &1703&2909&4417\\ \midrule
\papertablerows{tables/rows-seeds}
\bottomrule\end{tabular}
\end{table}

\begin{table*}[t]\centering
\caption{Internal test confusion counts. Each column corresponds to a true grade. Triplets give predicted counts for grades 2, 3 and 4. Grade totals are 8, 6 and 15 across all 11 arms.}
\label{tab:sup-confusions}\footnotesize
\begin{tabular}{@{}lrrr@{}}\toprule
Training arm & True grade 2 (2/3/4) & True grade 3 (2/3/4) & True grade 4 (2/3/4)\\ \midrule
\papertablerows{tables/rows-confusions}
\bottomrule\end{tabular}
\end{table*}

\begin{table*}[t]\centering
\caption{Prespecified between-arm differences in internal test macro recall (percentage points). The intervals use 5,000 paired patient bootstrap draws stratified by true grade and are conditional on the fitted ensembles. The primary comparison is ArcMFA minus Zhao.}
\label{tab:sup-contrasts}\footnotesize
\begin{tabular}{@{}lrrr@{}}\toprule
Comparison & Difference & 2.5th percentile & 97.5th percentile\\ \midrule
\papertablerows{tables/rows-contrasts}
\bottomrule\end{tabular}
\end{table*}

\begin{figure*}[t]
\centering
\includegraphics[width=.96\textwidth]{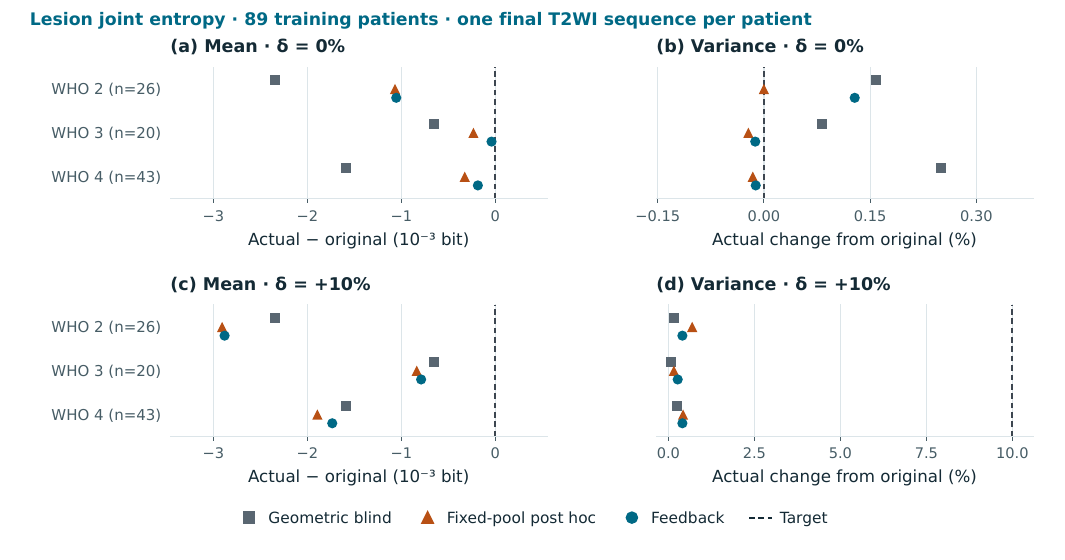}
\caption{Routine T2 training set. Patient-weighted descriptor moments by grade and generation policy. Each grade is compared with its original image baseline (26/20/43 patients for grades 2/3/4). Requested variance gains are 0 and 10\%. Actual gains are shown relative to the same original class variance.}
\label{fig:sup-t2moments}
\end{figure*}

\paragraph*{Image change and class-dependent coverage}
Under the selected full-feedback policy, relative whole-lesion-component volume changes ranged from $-0.491\%$ to $+0.405\%$ (median zero) across 89 training patients, including 14 fallbacks. Two grade-4 patients originally had the extreme class volumes. The smallest decreased from 7,209 to 7,200\,mm$^3$ and the largest increased from 224,160 to 224,164\,mm$^3$. Thus even small edits can extend a finite cohort's empirical range. Volume was never part of the class loss. Original and achieved mean/variance values for both target settings are shown in Fig.~\ref{fig:sup-t2moments}. They do not establish pathology preservation.

\begin{table*}[t]\centering
\caption{Full-feedback eligibility on the 89 fitting patients at the selected target. Each entry lists patients with the family registered on the original, with an accepted candidate using that family, and with the family in their final image. A patient can contribute to more than one family.}
\label{tab:sup-coverage}\footnotesize
\begin{tabular}{@{}lrrrr@{}}\toprule
Grade & Patients & Outer boundary & Internal interface & Texture\\\midrule
2 &26&26/23/22&9/8/6&20/15/13\\
3 &20&20/15/12&17/11/9&19/13/12\\
4 &43&43/37/31&38/31/27&31/20/19\\
All &89&89/75/65&64/50/42&70/48/44\\
\bottomrule\end{tabular}
\end{table*}

Table~\ref{tab:sup-coverage} uses the 89 fitting patients as the denominator. A window with one visible family may have others absent. Under full feedback, complete three-family edits occurred in 3/26, 6/20 and 14/43 patients in the respective grades. The original scans, candidate measurements and fixed classifier crops distinguish anatomical eligibility, output acceptance and changes measured at the classifier input.

\begin{table}[t]\centering
\caption{Original availability and technical retention in the 89 fitting patients. The first two columns count patients and windows containing all allowed lines on the original. Edited counts any eligible retained edit from the permitted subsets. All used requires every allowed family in the final version.}
\label{tab:sup-yield}\scriptsize\setlength{\tabcolsep}{2pt}
\begin{tabular}{@{}lrrrr@{}}\toprule
Allowed & Original patients & Windows & Edited & All used\\\midrule
Outer &89&4,699&88&88\\
Interface &64&1,695&63&63\\
Texture &70&1,583&62&62\\
Outer + interface &64&1,693&81&41\\
Outer + texture &70&1,583&78&50\\
Interface + texture &47&560&72&22\\
All three &47&560&75&23\\
\bottomrule\end{tabular}
\end{table}

Single-family arms share an upper point budget of three. Because each family has its own capacity and visibility conditions, the selected number of trajectories and the number of patients with a measurable edit can differ. These policy comparisons include applicability in practice.

\paragraph*{Common original-image eligibility}
A complementary training-only check used the same 47 out-of-fold patients for all eight family configurations. Each had a registered five-slice window in the original scan where all three families could be tracked with one trajectory each. Eligibility was determined before rendering. Rejected edits remained in the denominator. The eight ensembles were those fitted in their original folds. The comparison conditions on anatomical availability and does not equalize the number of lines or controls actually retained by different policies (Table~\ref{tab:sup-common-families}).

\begin{table}[t]\centering
\caption{Out-of-fold grading in the 47 training patients with common original-image eligibility. Values are macro recall (\%) and correctly classified / eligible by grade.}
\label{tab:sup-common-families}\footnotesize\setlength{\tabcolsep}{2.5pt}
\begin{tabular}{@{}lrrrr@{}}\toprule
Configuration & Recall & Grade 2 & Grade 3 & Grade 4\\\midrule
\papertablerows{tables/rows-preeligible}
\bottomrule\end{tabular}
\end{table}

\paragraph*{Post hoc analysis of missed grade-3 detections}
We analyzed the existing ensemble predictions, measurements of training inputs and clinical records. In the out-of-fold, validation and test sets, respectively, the original-image ensemble detected 1/20, 0/7 and 0/6 recorded grade-3 patients. Zhao detected 2/20, 0/7 and 0/6, and ArcMFA detected 3/20, 0/7 and 0/6. ArcMFA assigned grade~3 to 7/89, 1/31 and 2/29 patients of any grade. Its grade-3-versus-rest AUROCs were 0.645, 0.405 and 0.522. The test estimate uses six positive and 23 negative patients.

\begin{table}[t]\centering
\caption{Post hoc analysis of the six test patients with a recorded grade of 3. Columns give ArcMFA's mean probabilities (\%) over the three prespecified seeds, the assigned grade and the maximum probability minus the grade-3 probability (pp).}
\label{tab:sup-grade3-audit}\footnotesize\setlength{\tabcolsep}{3pt}
\begin{tabular}{@{}rrrrrr@{}}\toprule
Study ID & $p_2$ & $p_3$ & $p_4$ & Assigned & Gap\\ \midrule
92  &16.15&14.44&69.41&4&54.98\\
163 &0.41&3.18&96.40&4&93.22\\
323 &40.48&13.51&46.01&4&32.49\\
672 &57.59&10.64&31.77&2&46.95\\
883 &41.75&8.93&49.32&4&40.39\\
994 &30.58&33.09&36.33&4&3.25\\
\bottomrule\end{tabular}
\end{table}

Grade~3 ranked last in four of the six cases (Table~\ref{tab:sup-grade3-audit}). The fixed-pool ensemble alone detected ID~994. Among the three full-feedback models, only seed~1703 assigned that patient grade~3. No other recorded grade-3 test patient received a grade-3 vote in that arm. Compared with original-image training, full feedback changed IDs~323 and~883 from grade~2 to grade~4. The common input crop covered 76.48--100\% of the original annotated lesion voxels in the six, including full coverage in IDs~163 and~883.

We compared the structured grade with the grade explicitly written in the released integrated diagnosis for all 149 patients~\cite{bartnik2026waw}. The three discordant pairs, in structured/text order, were fitting ID~82 (2/3) and test IDs~163 (3/4) and~904 (4/3). Both fields recorded grade~3 for the remaining five grade-3 test cases. Pathological adjudication would require independent evidence. All reported endpoints use the original structured labels and the locked decision rule.

The fitting loss used inverse-frequency class weights. Full feedback supplied a measurably different classifier input for 15/20 grade-3 fitting patients, with an original-image fallback for five. All arms drew on the same 20 grade-3 training patients. Both limited patient coverage and limited information in a single T2 sequence are plausible explanations. This post hoc analysis cannot assign causal effects to either factor.

\FloatBarrier
\section{Full-Volume Grading Across Training Seeds}
\label{sup:full-volume}
Each cohort used separate fits of the three augmentation policies at matched seeds. Each fit used the final epoch. Test inputs included all 155 original axial slices within the common patient-specific in-plane field of view. The ensembles average the three probability vectors for a patient before assigning the grade. The mean of three seed-level macro recalls generally differs from this ensemble result.

UCSF baseline identifiers were normalized to a four-digit numerical suffix. Within each grade we ordered the SHA-256 digests of the UTF-8 string \texttt{ucsf-pdgm-v5-grading-20261128|} followed by that subject's normalized ID. The first 20\% (rounded to the nearest patient) were assigned to testing, the next equal number to validation and the rest to fitting. All 495 conventional T2--mask pairs were available and shared a $240\times240\times155$ grid with 1-mm isotropic spacing~\cite{calabreseucsfv5}. WAW reused its frozen split. Cropping the new WAW inputs to the previously used axial planes reproduced the archived training and validation original tensors for all 120 patients and the paired training tensors for all 89 patients. Threshold estimation, augmentation and fitting used only the training portion of each cohort. Each model received two exposures per patient per epoch, with 360 updates on WAW and 1,125 on UCSF over 45 epochs.
\begingroup
\newcommand{\WholeVolumeOriginal}{Repeated originals}
\newcommand{\WholeVolumeZhao}{Zhao 2.5D}
\newcommand{\WholeVolumeOurs}{\textbf{ArcMFA (Ours)}}
\begin{table}[!t]\centering
\caption{Internal test macro recall (\%, $\uparrow$) for the whole-volume fits. Each seed column evaluates one classifier. The ensemble averages the three probability vectors per patient before predicting a grade and calculating macro recall. Bold numbers mark positive column maxima within each cohort, including ties.}
\label{tab:sup-whole-grades-seeds}\footnotesize\setlength{\tabcolsep}{3pt}
\begin{tabular*}{\columnwidth}{@{\extracolsep{\fill}}lrrrr@{}}\toprule
Training arm & 1703 & 2909 & 4417 & Ensemble \\\midrule
\papertablerows{tables/rows-whole-seeds}
\bottomrule\end{tabular*}
\end{table}
\endgroup

\FloatBarrier
\section{Joint Routine T2WI: Measurement and Reproducibility}
\label{sup:t2wi-multiline}

This section describes the matched T2WI experiment. Sections~\ref{sup:source}--\ref{sup:moments}, \ref{sup:routing} and~\ref{sup:direct} detail the earlier T1c generator, classification and class-moment experiments. Sections~\ref{sup:profiles} and~\ref{sup:organ-validation} detail the task rules and organ-specific evidence. Section~\ref{sup:hg0015} describes the separate BraTS technical control.

\paragraph*{Source grid and prespecified design}
The study used the released preoperative, coregistered WAW-Glioma v3 T2WI and multicompartment masks, with 1-mm isotropic voxels in the frozen training split~\cite{bartnik2026waw}. We recorded hashes of the source volumes, cohort split, contour table, selected arcs and window prescriptions. The point-layout search retained at most 96 states per plane and capped the source drift between neighboring planes at 3.75\,mm/mm. Within the 5-mm through-plane radius, the numerical search weighted squared drift per unit distance by $0.04w_{zk}$ and squared differences of tapered unit-dose vectors by $0.06w_{zk}/h_{zk}$. The nominal in-plane support radii were 6\,mm for the boundary and label interface and 5\,mm for texture. The geometry calculation also checked the response-matrix condition number against $10^4$.

\paragraph*{Independent feature probes}
We fixed the normal probe lines on the original arcs before rendering and excluded control anchors from every compared configuration. An eligible arc generally supplied three probes, with two in some cases. The registered probe set was reused across configurations and directions. The normal profile radius was 4.5\,mm, with intensity sampled every 0.05\,mm. For an outer boundary the measured crossing is between the target and background. For an interface it is between the named labels. Interface acceptance also checks opposite area changes on the two sides and a positive net transfer for the requested direction within 3.5\,mm of the selected arc. At the center, at least half of all registered probes must attain the direction and amplitude gate. The median signed shift among valid readings must also meet this gate. Every active plane must supply a feature reading, and the largest neighboring difference in the measured displacement is limited to 2.3\,mm for boundaries or interfaces and 1.9\,mm for texture.

\paragraph*{Texture and sampling}
The texture probe reidentifies the fixed original gray level and neighboring levels in the edited intensity profiles. It checks crossing uniqueness, agreement of the neighboring landmarks and retention of the texture label in the local interpolation neighborhood. The same probe is also evaluated directly in the original image at the inverse-mapped coordinates. We measure the difference between the crossing locations from this direct evaluation and from the resampled MRI grid. At patient 13's failed third texture probe on slice~85, the grid and direct signed shifts were $+0.255894$ and $+0.085548$\,mm. Their absolute difference, $0.170346$\,mm, met the 0.35-mm tolerance. The direct reading was below half the grid amplitude, so the candidate was rejected. The three center readings at slice~84 were $+1.00$, $+1.03$ and $+0.29$\,mm for boundary, interface and texture. In patient 63's accepted center plane the interface shifted toward label 3, with a net 3\,mm$^2$ of the local band transferred from label 3 to label 2.

\paragraph*{Cross-feature responses}
Discrete support overlap records the number of spatial grid nodes after permission clipping shared by two feature families. A stricter measure flags any off-diagonal response of magnitude greater than $10^{-8}$ from one family at another family's control source. Four of 94 three-arc prescriptions met that condition across two patients. Both signs in patient 183 failed inverse checks, despite solving the control constraints. On slice~88 the boundary and interface shared 34 nodes, and the boundary response at the interface control was 0.507. Summing independently solved coefficients would have produced about 0.254\,mm of control error there. The complete system gave a maximum control error of $1.24\times10^{-16}$\,mm over the window. Both signs in patient 474 passed geometry and failed measured interface displacement. Thus 0/4 prescriptions with direct cross-family response passed full technical acceptance.

\paragraph*{Matched counts and reproducibility}
The matched comparison includes 235 distinct prescriptions and 94 within-patient directional pairs. An additional window in patient 13 centered at slice~62 lacked a texture track. Its two- and three-arc requests retained the original and are outside the matched denominator. The measurements record the physical coordinates of controls and probes, layer response matrices and reasons for rejection. Independent verification of 804 NIfTI files across all 48 windows checked the grids, source crops, end planes, control counts, candidate images and retained outputs. The illustrated cases are the lowest numeric patient IDs with a rendered candidate in the accepted and image-rejected three-arc groups at positive texture dose. Reconstructing the illustrated cases reproduced all measurements, voxel arrays and affines.

\section{Input and source proposals for the T1c evaluation}
\label{sup:source}

\paragraph*{Physical coordinates and target}
We use the axial axis of the common image and segmentation lattice.
For in-plane index $v$ and layer $k$, the planar physical coordinate
is $x_k(v)=U^\top(A_\parallel v+ka_{\rm sl})$, where $U$ is an
orthonormal basis for the slice plane and $A_\parallel,a_{\rm sl}$
are the in-plane and through-plane columns of the spatial affine
in millimetres. The plane separation is $h=n^\top a_{\rm sl}$ for
the oriented unit normal $n$. This accounts for in-plane offsets
between layers when the affine is sheared.

The WAW-Glioma segmentation~\cite{bartnik2026waw} contains necrotic
core, FLAIR abnormality, and contrast-enhancing tumor (codes 1, 2,
and 3). The boundary target is the largest 26-connected component
of labels 1 and 3 jointly. If the core is empty, the boundary target
is the largest FLAIR-abnormal component. The connected component
of all lesion labels that contains this target defines the whole
lesion for interior source selection. The unaffected other lesions
are protected, as are separate core components for the boundary
proposal. The label for FLAIR abnormality may include oedema or
infiltrative signal. The release provides no voxelwise pathological
reference for that distinction.

\subsection{Boundary proposals}
\label{sup:wall}

We trace oriented exposed pixel sides in the original target mask
with the target on the left. Diagonal contacts follow the
four-connected boundary. An arc is a consecutive section of this
ring with half-width at most 5.5 mm and at most $0.29P_k$, where
$P_k$ is the slice perimeter. Tangents use centred secants up to
1.8 mm on each side. Seeds cover up to five slices at least 3 mm
apart, each with at least 20\% of the largest target section.
Candidate centres are spaced about 3 mm along the rings. The WAW
configuration considers up to five wall proposals.

The first matching step measures spatial and tangent support.
Candidate centres form branches through contiguous runs of
admissible centres. References include the immediately preceding
accepted arc, the earlier accepted arc within range, and
next-slice original contours when available. The previous centre
shift contributes a forecast with weight 0.6. For layers separated by
$\delta_{ij}=h|i-j|$, the direct weights are
$w_{ij}=[1-\delta_{ij}/(10\,\mathrm{mm})]_+^2$. A side has support
if one of its eight nearest reference midpoints, or fewer if
unavailable, has tangent dot product at least 0.62 and falls within
$0.65\,\mathrm{mm}+0.65\delta_{ij}+0.22s_{\max}$, with $s_{\max}$
the larger in-plane voxel step. A matched side must receive votes
from the immediately preceding arc and at least 55\% of the
available weight. An arc of length $L_k$ needs total support of
at least $\max(3\,\mathrm{mm},0.52L_k)$, a contiguous run of at
least $0.24L_k$, and support outside competing centres.

The second step tests uniqueness and stability. Within each
branch, prefer greater matched length, a longer continuous run,
and smaller mismatch, in that order. Across branches, the best
must exceed the runner-up by more than 0.35 mm of total support.
If totals are tied to $10^{-8}$ mm, the same margin applies to the
longest run. We repeat the test at the original location and eight
offsets of radius 0.35 mm. The qualifying set and unique winner
must remain the same at all nine locations. A gap of at most
1.5 mm may be bridged if its flanks are compatible and both
flanks and gap avoid competing branches. The gap contributes
neither votes nor controls. Extension ends when a reliable match
is absent. This study requires at least five paired layers.

Controls are centres of pixels that own a matched side on the
target side. Each control takes the arclength coordinate of the
eligible side closest to the arc centre. The proposed shared
control count is the rounded value of
$64\operatorname{median}_k(L_k/P_k)$, clipped to $[2,6]$ and
reduced as necessary for jointly feasible layouts. Ordered
controls are separated by at least 2 mm along the arc.
Dynamic programming connects layouts with matching ranks
within $2.75h$ of each other in adjacent layers. The search uses
up to 24 candidate points and 256 spaced layouts per layer.
A bounded differential-evolution search adapted from
MHOA~\cite{liu2026positive,storn1997differential} uses a
population of 12, five generations and mutation weight 0.5.
The source gene requests a position within $\pm 2$ mm of
its initial arclength coordinate. At each layer, the layout
minimizes the joint squared projection residual to those
requests. We consider up to four evolved layouts and the
dynamic-programming layout. This search supplies positions for
the prescribed signed profile. Final geometry is checked after
defining the profile and constructing the dense field.

\subsection{Interior proposals}
\label{sup:interior}

Interior controls belong to the selected whole lesion and are at
least 2 mm from its exterior. We conservatively bound this
distance from below using distances to background voxel centres,
a half-voxel-diagonal subtraction, and a metric correction for
nonorthogonal grids. Within each labelled subregion, select up
to three seeds by descending gradient magnitude in original
normalized T1c smoothed in-plane with a Gaussian of $\sigma=0.65$
voxels. Seed centres are at least five voxel-index steps apart.
For each seed, try groups of two or three points along the in-plane
lattice axes, with point spacing at least 2 mm. All points retain
the same original label and lie in one 26-connected component
of that label.

The group follows consecutive layers in both directions. Let
$t$ be its trial translation and $\Delta I_{\max}$ be the largest
pointwise change in smoothed normalized intensity. Among
translations with valid component membership and clearance,
$\|t\|\leq2.75h$, and $\Delta I_{\max}\leq0.20$, choose the one
minimizing $\|t\|^2+12(\Delta I_{\max})^2$ in physical millimetres
and normalized intensity. Stop at the first infeasible layer and
require at least five retained layers. The normalized gradient
at the seed gives the planar displacement axis, with its dominant
component oriented positive. Rank proposals by largest amplitude
admitted by the control constraints, then by track length,
control count and seed gradient magnitude. This proposal process
uses the same image and segmentation rules for all clinical classes.

\subsection{Profile and preflight}
\label{sup:profile}

For matched layers bracketed by zero-displacement planes $k_-$
and $k_+$ and peaking at $k_\ast$, define
\begin{align}
t_k &= \operatorname{clip}_{[0,1]}
 \min\left(\frac{k-k_-}{k_\ast-k_-},
            \frac{k_+-k}{k_+-k_\ast}\right),\\
\tau_k &= S(t_k), \quad S(t)=t^2(3-2t).
\end{align}
All requests use signs at 0.5, 1, and 2 mm. For the boundary
site, test a constant direction from the mean outward normal at
the peak and a smoothed local normal field. This field uses a
2 mm axial standard deviation and a one-source standard
deviation along the ordered controls. Require positive projection
onto the original outward normal $\nu_{ka}$ at every control
$a$ on layer $k$. With signed dose $s$ and direction $\hat g_{ka}$,
\begin{equation}
 d_{ka}=\frac{s\tau_k\hat g_{ka}}
 {\max_{j,b}\tau_j\hat g_{jb}^{\top}\nu_{jb}}.
 \label{sup:dose}
\end{equation}
Boundary dose is a signed peak normal projection. For the
interior site, the denominator is one and $\hat g_{ka}$ is the
normalized seed-gradient vector, so the dose is the signed peak
shift along that axis. The controlled comparison uses the same
physical displacement vector at both source locations.

Support radii $r_{ka}$ are capped at 9 mm, reduced near image
bounds or other protected points and required to be at least
3.5 mm. The protection distance includes an in-plane lattice
diagonal as a guard. The control limit is
$\|d_{ka}\|\leq\tau_k\min(3\,\mathrm{mm},0.33r_{ka})$.
Limits on the normalized adjacent-layer source and displacement
slopes are 2.75 and 0.85, including the transition to zero for
displacements. The within-layer ratio of adjacent control-vector
difference to physical separation is at most 0.46. Require
\begin{equation}
 E_a=\sum_{i<j:\,w_{ij}>0}\!
 \frac{w_{ij}}{\delta_{ij}}\|d_{ja}-d_{ia}\|^2,\qquad
 \max_a E_a\leq4\,\mathrm{mm}.
 \label{sup:energy}
\end{equation}
Telescoping and weighted Cauchy--Schwarz give
$\|d_{ja}-d_{ia}\|\leq
\sqrt{E_a}(\sum_{k=i}^{j-1}h/w_{k,k+1})^{1/2}$ on a path
of positive adjacent weights.

\section{Deformation and output checks for the T1c evaluation}
\label{sup:fields}

\paragraph*{Compact field}
Let $c_k$ be the source mean and
$R_k=\max_a(\|p_{ka}-c_k\|+r_{ka})$. The original
controls $(p_{ka}-c_k)/R_k$ are joined by eight anchors
of zero displacement equally spaced on the unit circle.
For the normalized query $\tilde x=(x-c_k)/R_k$, let
$(\xi_b,e_b)$ be the combined control coordinates and vectors.
The affine MLS fit~\cite{schaefer2006image} solves
\begin{equation}
\mathop{\arg\min}_{\beta,H}
\sum_b\omega_b\|\beta+H\xi_b-e_b\|^2+
10^{-10}\|H\|_F^2,
\end{equation}
where $\omega_b\propto
1/\max(\|\xi_b-\tilde x\|^2,10^{-12})$ sum to one.
We multiply its output by $W_k(x)=1-\prod_a(1-\psi_{ka}(x))$,
where $\psi_{ka}(x)=S([1-\|x-p_{ka}\|^2/r_{ka}^2]_+)$.
We enforce the prescribed vectors at the control lattice nodes,
with zero displacement at the packed grid boundary.
The computational field bilinearly interpolates the in-plane
samples and linearly interpolates between slices, with fixed
through-plane coordinates.

\paragraph*{Dense bounds and inverse resampling}
The in-plane acceptance checks require $\det(I+D u_k)\geq0.24$
and $\|D u_k\|_2\leq0.79$ throughout each cell. In a bilinear
cell the two derivative columns have the same mixed derivative
vector, which cancels the cross term in the determinant.
The determinant is affine in-plane and bounded at the corners.
The convex norm is likewise bounded at the corners. At the
interpolated slices, the determinant at each in-plane corner
is quadratic in the layer fraction. We check for positivity at
its minimum over that interval, including any interior minimum.
The permitted adjacent-plane field difference on the common
physical lattice is at most $0.95h$. Through-plane interpolation
preserves the contraction bound by convexity, yielding
$\|(x+u_k(x))-(y+u_k(y))\|\geq0.21\|x-y\|$.
For output location $y$, iterate $x\gets y-u_k(x)$ up to 75
times. Verify finite, in-domain inverse coordinates with residual
at most $5\times10^{-4}$ mm.

Apply the inverse coordinates to MRI by linear interpolation
and to integer labels by nearest-neighbour sampling.
We check that protected labels and signal remain unchanged,
the target remains one 26-connected component, and its spatial
separation from protected regions is preserved. Separate resampling
with the recorded inverse coordinates verifies a maximum intensity residual of
$10^{-5}$, exact label agreement and unchanged voxels outside
the support. Diagnostic fields are identified separately from accepted candidates.

\paragraph*{Visibility and clinical evidence}
The boundary site requires an observed displacement norm of at
least 0.5 mm at an arc midpoint and a change in the target's
discrete mask. The interior site requires a source displacement
of at least 0.5 mm and normalized T1c change of at least
0.02 in at least eight original whole-lesion voxels. Its outer
mask may remain the same. Thus per-site yield describes
eligibility under the corresponding visibility rules.

The evidence gate preserves the presence or absence of enhancing
and necrotic regions and keeps each originally present enhancing
or necrotic volume within 10\% of its original value. The
enhancing fraction of the combined core may change by at most
0.03. If both original enhancing and FLAIR-abnormal regions have
at least 20 voxels, the difference between their T1c medians
must remain measurable and change by at most 0.05. These tolerances
are applied on the original intensity scale. Clinical reference
grade and IDH status are taken from the data release.

\section{Patient data and classifier for the T1c evaluation}
\label{sup:data}

\paragraph*{Patient flow}
WAW-Glioma v3 is distributed as de-identified data under CC BY
4.0~\cite{bartnik2026waw}. We used the delayed postcontrast T1
sequence (T1c) and associated preoperative segmentation. The
released skull-stripped, coregistered volumes have a
$240\times240\times155$ grid with 1 mm isotropic spacing.
Axis flips and permutations give a canonical RAS orientation.
The five source archives or metadata files all matched the
publisher's MD5 checksums.

The data join retained 152 of 192 records with image, mask and
grade. Within each grade, patients were sorted by increasing
SHA-256 digest of \texttt{waw-grade-v1|} followed by the patient
ID. Validation and test each initially contained the rounded
value of 20\% of the grade group, allocated after training in
that order. Before model fitting, we audited the decoded image
arrays. Two test records shared an identical T1c and affine but
had different grades (583, grade 2 and 470, grade 3). Their
masks differed at 79 voxels. We excluded both records and kept
the original assignment for all other patients. To screen for
near duplicates, we also compared nonzero-support and mask
hashes and the cosine similarity of volumes sampled every
fifth voxel. We examined full-resolution images if either hash
matched or sampled cosine was at least 0.995. A positive
intensity-scaled fit with relative residual at most 0.02 or an
identical segmentation warranted review. The screen flagged
no additional pairs. The final grade splits contain
90/31/29 patients. The IDH endpoint excludes missing results
and contains 87/30/27 patients. The dataset record describes
de-identification. The original ethics approval identifier and
consent route are unavailable in that record.

\paragraph*{Classifier input and architecture}
The T1c scale is fixed by the original nonzero intensity percentiles
(1st and 99th). We scale the interval to $[0,1]$, clip values and
retain zero background. The physical patch is centred on the
original whole-lesion bounding box and sampled as $48\times80
\times80$ with axial layers first. Isotropic spacing is at least
1.25 mm and adjusted to contain the bounding box and 16 mm
of total context along each axis. All versions of a patient use
one physical grid. The released expert segmentation supplies
the crop at training and test time. The network input is T1c
alone, evaluated in these localized patches.

Sixteen consecutive axial triplets pass through shared 2D
convolution blocks of widths $(16,24,40,64)$, kernel sizes
$(5,3,3,3)$, and strides $(2,2,2,1)$, each with batch
normalization and GELU. The mean and maximum of each feature
map yield a 128-component triplet embedding. A 64-channel 1D
convolution of length three over the ordered embeddings uses
batch normalization and GELU. Global mean and maximum pooling
across this axis precede a 64-unit head and 0.20 dropout. The
output has two classes for IDH and three for grade.

\paragraph*{Training and model selection}
Each condition exposes the same training patients to their
original and one fixed selected version per epoch. A patient
from class $y$ has weight $n/(C n_y)$ in cross-entropy for $C$
classes and $n$ training patients. The affine control draws
independent parameters per patient with a fixed seed (83109),
rotation in $\pm 10^\circ$, translation in $\pm3$ patch pixels
on each axis, and scale in $[0.95,1.05]$. All slices share the
transformation. For local candidates without moment matching,
rank by decreasing number of original lesion voxels with
normalized T1c change of at least 0.02, then changed whole-mask
and core voxels, absolute dose and candidate ID.

AdamW uses peak learning rate $9\times10^{-4}$ and weight
decay $10^{-3}$. There are 45 epochs, 12 patients per mini-batch,
and 360 parameter updates per seed. Learning rate increases
linearly for three epochs and decays by a cosine schedule to
one tenth its peak. We use PyTorch 2.5.1, CUDA 12.4, one RTX
4080 SUPER, and bfloat16 autocasting during training. Inference
averages the probabilities from seeds 1703, 2909 and 4417.
Validation macro recall selects the nominal moment target
$\rho$ between 1.0 and 1.1, with a tie assigned to the smaller
target. The cohort test uses original images only. The original
case 883 was designated before model fitting as the first
grade-3 test record in allocation order. The frozen ensembles
evaluate its original and variants for the paired illustration.
Confidence intervals come from 5,000 class-stratified paired
patient bootstrap draws with seed 16051, conditional on the
chosen split and fitted ensemble.

\section{Candidate yield and complete held-out results}
\label{sup:results}

\begin{table*}[t]
 \centering
 \caption{Candidate yield by location and absolute requested dose.
 Each row covers both signs for each of 90 training patients.
 Whole masks are compared among candidates admitted by both checks.}
 \label{tab:sup-dose}
 \begin{tabular}{lrrrrr}
 \toprule
 Location & Dose (mm) & Requested & Geometry pass & Evidence and geometry pass &
 Whole mask unchanged\\
 \midrule
 Boundary &0.5&180&10&10&6\\
          &1.0&180&169&163&37\\
          &2.0&180&42&42&0\\
 Interior &0.5&180&178&178&178\\
          &1.0&180&178&172&134\\
          &2.0&180&96&92&35\\
 \bottomrule
 \end{tabular}
\end{table*}

The two sites provide 657 evidence-admissible variants in 90
training patients (Table~\ref{tab:sup-dose}). There are 81
patients with at least one eligible candidate from both sites.
The median absolute shift in joint entropy is 0.00846 bits
for eligible boundary variants (interquartile range
0.00416--0.01562) and 0.01033 bits for interior variants
(0.00552--0.01999). The median number of altered whole-mask
voxels is 128 and 0, respectively. These summaries count
repeated observations from individual patients.

Tables~\ref{tab:sup-grading} and \ref{tab:sup-idh} give all
patient-level classification results. Point estimates for the
validation-selected moment arm fall below those of consistent
in-plane affine augmentation on both endpoints. Across the
seven conditions, one or two of six grade-3 test patients are
classified correctly.

\begin{table*}[t]
 \centering
 \caption{Frozen grade classification in 29 test patients.
 Confusion tuples give predicted counts in grade order $(2,3,4)$
 for each true grade. Asterisk marks the moment target selected
 on the validation set. AUROC is macro-averaged one-versus-rest.}
 \label{tab:sup-grading}
 \begin{tabular}{lccccccc}
 \toprule
 &\multicolumn{2}{c}{Macro recall (\%)} & AUROC & Accuracy
 &\multicolumn{3}{c}{Test confusion by true grade}\\
 \cmidrule(lr){2-3}\cmidrule(lr){6-8}
 Training condition & Val. & Test (95\% CI) & (\%) & (\%) & Grade 2 & Grade 3 & Grade 4\\
 \midrule
 Original &49.63&65.83 [53.33, 79.17]&74.43&75.86&(7,0,1)&(2,1,3)&(1,0,14)\\
 Axial affine &42.22&73.61 [58.33, 88.89]&78.15&82.76&(7,0,1)&(1,2,3)&(0,0,15)\\
 Boundary geometry &45.93&57.22 [41.39, 73.33]&71.48&65.52&(6,0,2)&(2,1,3)&(2,1,12)\\
 Both sites, geometry &49.63&57.22 [41.39, 73.33]&72.72&65.52&(6,0,2)&(2,1,3)&(2,1,12)\\
 Both sites, evidence &49.63&65.00 [47.78, 82.50]&76.09&72.41&(6,0,2)&(1,2,3)&(1,1,13)\\
 Moments ($\rho=1.0$)$^\ast$ &49.63&61.39 [47.22, 75.84]&75.61&68.97&(7,0,1)&(2,1,3)&(3,0,12)\\
 Moments ($\rho=1.1$) &45.93&69.17 [53.61, 84.72]&73.29&75.86&(7,0,1)&(1,2,3)&(1,1,13)\\
 \bottomrule
 \end{tabular}
\end{table*}

\begin{table*}[t]
 \centering
 \caption{Frozen IDH classification in 27 test patients.
 Confusion tuples give counts predicted as wild type and mutation
 for each true marker status. Asterisk marks the validation selection.}
 \label{tab:sup-idh}
 \begin{tabular}{lcccccc}
 \toprule
 &\multicolumn{2}{c}{Macro recall (\%)} & AUROC & Accuracy
 &\multicolumn{2}{c}{Test confusion by true status}\\
 \cmidrule(lr){2-3}\cmidrule(lr){6-7}
 Training condition & Val. & Test (95\% CI) & (\%) & (\%) & Wild type & Mutation\\
 \midrule
 Original &77.78&70.33 [52.20, 85.44]&80.22&70.37&(9,4)&(4,10)\\
 Axial affine &76.39&77.47 [62.09, 92.31]&84.07&77.78&(9,4)&(2,12)\\
 Boundary geometry &75.00&77.47 [62.09, 92.31]&82.97&77.78&(9,4)&(2,12)\\
 Both sites, geometry &73.61&77.47 [62.09, 92.31]&84.62&77.78&(9,4)&(2,12)\\
 Both sites, evidence &76.39&77.47 [62.09, 92.31]&85.71&77.78&(9,4)&(2,12)\\
 Moments ($\rho=1.0$) &70.83&73.63 [58.24, 88.74]&80.77&74.07&(8,5)&(2,12)\\
 Moments ($\rho=1.1$)$^\ast$ &75.00&73.90 [56.04, 89.01]&80.22&74.07&(9,4)&(3,11)\\
 \bottomrule
 \end{tabular}
\end{table*}

\subsection{Post hoc grading diagnosis}
\label{sup:diagnosis}

Comparing the validation-selected $\rho=1.0$ arm with repeated
originals, the number of correct test predictions changes from
7/8 to 7/8 in grade 2, 1/6 to 1/6 in grade 3, and 14/15
to 12/15 in grade 4. Grade 2 has one flip in each direction.
Both newly incorrect grade-4 patients are predicted as grade 2.
Their probability margins $p(4)-p(2)$ shift from 0.136 to
$-0.219$ and 0.021 to $-0.065$. Thus the entire net ensemble
macro recall change is $(-2/15)/3=-4.44$ percentage points
(paired 95\% CI $[-17.22,8.33]$). The two-sided paired exact
test using the macro recall difference and all $2^4$ possible
method swaps within the four discordant patients gives $p=0.625$.
Accuracy McNemar's
two-sided exact test also gives $p=0.625$. On validation,
the grade-wise correct counts stay at 5/9, 0/7 and 14/15.
The test macro recall contrasts calculated separately by seed are
$+3.33$, $-15.83$, and $+4.17$ points for seeds 1703,
2909, and 4417. The sign reversal across seeds and the wide
patient interval limit the interpretation of the test drop.

The $\rho=1.0$ arm and the image-evidence arm share the same
eligible candidate pools. The latter selects 53 boundary and
37 interior variants, with 42 requests at 1 mm and 48 at 2 mm.
Moment selection yields 37 boundary and 53 interior variants,
with 54 requests at 0.5 mm, 29 at 1 mm, and seven at 2 mm.
After resampling to the actual classifier patch, the median
fraction of original lesion voxels with at least 0.02 absolute
signal change is 2.23\% under evidence ranking and 0.66\%
under $\rho=1.0$ selection. Over the full patch these fractions
are 0.117\% and 0.030\%, respectively. Thus the entropy selector
jointly changes location, amplitude and the extent of MRI
perturbation presented to the network. Their individual causal
effects remain unresolved by these comparisons.

\subsection{Training-only five-fold check}
\label{sup:crossfit}

We repeated the three grading conditions (original, both sites
with evidence, and both sites with evidence and $\rho=1.0$)
using the 90 original training patients only. Within grade,
patients were sorted by the SHA-256 digest of
\texttt{waw-grade-v1-train-crossfit|} followed by the patient ID
and assigned to folds cyclically. Each fold had 18 individuals,
with grade counts $(6,4,8)$ in the first and $(5,4,9)$ in the
remaining folds. The 72 fitting patients supplied the geometry
and evidence choices and, for the moments arm, the class
reference. Only the 18 withheld original MRI patches were
predicted. We used the same three seeds and architecture,
45 epochs, and 270 updates per fit at the smaller fold size.
Across five folds and three settings, this gives 45 fitted
models. The original validation and test patients were
excluded from this analysis.

Pooling the out-of-fold ensemble predictions gives macro
recall of 47.55\%, 50.50\%, and 49.98\% for originals,
evidence ranking, and $\rho=1.0$, respectively. Correct
grade-4 counts are 34/44, 34/44, and 35/44. For the
moment arm, the individual-seed contrasts relative to
originals are $+4.99$, $+5.45$, and $-1.28$ percentage
points. These results fail to reproduce the negative point
estimate from the original split. Fitting subsets overlap
across folds, so the fold comparisons are descriptive.

\section{Feasibility of training class moments}
\label{sup:moments}

\paragraph*{Feature and discrete objective}
For each T1c slice, quantize the centre intensity and mean
of its eight in-plane neighbours into 16 bins each on the
fixed original intensity scale. Compute the joint histogram
over that slice's labelled lesion voxels. With their number
$N_k$ and probabilities $p_k(a,b)$ on layer $k$, define
\begin{equation}
 h=-\frac{\sum_kN_k\sum_{a,b}p_k(a,b)\log_2 p_k(a,b)}
 {\sum_kN_k}.
\end{equation}
Each version supplies its own segmentation, hence its own
histogram region and area weights. The class reference
$\mu_0,V_0$ uses one feature value per original training
patient and population-moment denominators. We match these
statistics following the MHOA motivation~\cite{liu2026positive}.
When $V_0>0$, the loss for the chosen training variants equals
$(\mu_A-\mu_0)^2/V_0+(V_A/V_0-\rho)^2$. Coordinate descent
optimizes each class independently with 24 starts and at most
64 sweeps, updating raw first and second sums after each
replacement. The initial choices use the signal-ranked pool
order, three other deterministic starts, and 20 random starts
(seed $71251+y$ for class $y$). Replacement requires a decrease
in the objective. A patient with an admissible pool contributes
a nonidentity local variant. If that pool is empty, the
original serves as a fallback. Each patient has equal weight
within the class-moment objective.

\paragraph*{Upper bounds for one variant per patient}
Let $\mathcal J_i$ be the allowable options for patient $i$ in
a class of size $n$. The maximum attainable mean is
$n^{-1}\sum_i\max_{j\in\mathcal J_i}h_{ij}$ since
the maximizing indices can be chosen independently.
For any chosen values $h'_i$, their mean
minimizes $\sum_i(h'_i-c)^2$ over scalars $c$. Evaluating
at $c=\mu_0$ proves
\begin{equation}
\frac{V_A}{V_0}\leq
\frac{1}{nV_0}\sum_i\max_{j\in\mathcal J_i}(h_{ij}-\mu_0)^2 .
\end{equation}
Define $P=I-{\bf1}{\bf1}^\top/n$, the orthogonal projection
that removes the mean, and
$B_h^2=n^{-1}\sum_i\max_{j\in\mathcal J_i}|h_{ij}-h_{i0}|^2$.
The triangle inequality and $\|Pv\|_2\leq\|v\|_2$ give
\begin{equation}
\sqrt{V_A}=\|Ph'\|_2/\sqrt n\leq\sqrt{V_0}+B_h.
\end{equation}
The tighter bound applies for each class regardless of the
optimizer. In all five endpoint classes, the mean maximum is
below $\mu_0$ and the variance ratio upper bound below 1.1.
The classifier weights the selected and original images equally
within each patient. The resulting training mixture has variance
$(V_0+V_A)/2+(\mu_A-\mu_0)^2/4$.

\paragraph*{Post hoc within-patient probability mixture}
In a separate training-only analysis, we allow the original and
eligible variants to coexist in the options for each patient.
Let $z_{ij}=(h_{ij}-\mu_0)/\sqrt{V_0}$ and let $w_{ij}\geq0$
be a probability within patient $i$, with $j=0$ for the original.
Impose $\sum_jw_{ij}=1$ and $\sum_{ij}w_{ij}z_{ij}=0$.
The variance ratio then equals $n^{-1}\sum_{ij}w_{ij}z_{ij}^2$.
At $\rho=1$, we maximize the augmented probability
$n^{-1}\sum_i\sum_{j>0}w_{ij}$, under linear equality constraints
for both moments. For the largest feasible variance ratio
at the original mean, every $\lambda\in\mathbb R$ gives
\begin{equation}
 U(\lambda)=n^{-1}\sum_i\max_j(z_{ij}^2-\lambda z_{ij}).
\end{equation}
The mean constraint makes the subtracted term vanish in the
weighted sum, and each patient's average is at most its maximum.
Attained solutions and dual bounds agreed to numerical
precision. Recomputing the moments and sums of within-patient
probabilities from the stored weights gave residuals below
$10^{-12}$ for these equalities. Table~\ref{tab:sup-mixtures}
reports the maximal probabilities and variance ratios. These
are properties of the fitted sampling distribution over the
training set. The probability policy has no associated
held-out classification estimate.

\begin{table}[t]
 \centering
 \caption{Training-only probability mixture. The middle column
 is the maximum fraction of augmentations with both moments
 fixed. The last column fixes the original mean only.}
 \label{tab:sup-mixtures}
 \begin{tabular}{lrr}
 \toprule
 Class & Max. aug. (\%) & Max. variance ratio \\
 \midrule
 Grade 2 &41.43&1.006268\\
 Grade 3 &8.35&1.000018\\
 Grade 4 &31.67&1.001696\\
 IDH wild type &32.38&1.001490\\
 IDH mutation &25.59&1.002916\\
 \bottomrule
 \end{tabular}
\end{table}

\paragraph*{Patient-level entropy in one training case}
For case 660, an IDH-mutant grade-3 astrocytoma in the release,
the 64 nonempty axial planes contain 69,644 original lesion voxels.
The largest section at zero-based RAS index 119 contains 1,651
centers and has joint entropy 4.613711 bits. The implementation
computes each center's eight-neighbor mean on the full plane with
edge replication, counts only centers inside the mask, and assigns
normalized value one to the last of 16 bins. The area-weighted
mean is 5.035693111 bits, the value used in the training analysis.
The area-weighted variance among the 64 slice entropies
is 0.125834352 bits$^2$. Only the mean supplies this patient's
single value to the across-patient moment calculation. A second
version of the patient can be compared under the same definition.

\paragraph*{Nested physical dose limits}
We performed a post hoc training-only analysis with the same patient
membership, image-evidence gates and descriptor in every comparison.
For a physical cap $D$, the options for each patient contained the
original and all admissible signed versions with requested
$|d|\le D$. Raising $D$ retains every feasible weight assignment
from the smaller pool by giving the new versions zero mass.
At the original mean this proves containment of the attainable
variance interval. With freely mixed versions, attainable values
form an interval since the second moment is linear in the weights
on the fixed-mean slice of a convex set. Nested finite empirical
selections retain the containment property but may have gaps.
Table~\ref{tab:sup-caps} reports the upper endpoint for each class.
At grade 3, the number of qualified variants rose from 116 to 148
between 1 and 2 mm without increasing the upper limit. The
grade-4 limit increased across all three caps.

\begin{table}[t]
 \centering
 \caption{Maximum attainable variance increase at the original
 entropy mean, in percent. Each cap offers all smaller admissible
 doses and the original. Rows retain their original training patients.}
 \label{tab:sup-caps}
 \small
 \begin{tabular}{lrrr}
 \toprule
 Class & 0.5 mm & 1 mm & 2 mm\\
 \midrule
 Grade 2 &0.0000&0.6268&0.6268\\
 Grade 3 &0.0000&0.0018&0.0018\\
 Grade 4 &0.0322&0.1030&0.1696\\
 IDH wild type &0.0283&0.0904&0.1490\\
 IDH mutation &0.0000&0.2916&0.2916\\
 \bottomrule
 \end{tabular}
\end{table}

\begin{table*}[t]
 \centering
 \caption{Clinical label or measurement used for each profile,
 and the consequent candidate-level decision. The glioma rows describe
 the earlier T1c evaluation and state the evidence that would be required
 for a separate T2--FLAIR mismatch assessment. Sources define the labels
 or imaging findings. The deformation policies are research choices.
 Section~\ref{sup:organ-validation} reports the prostate
 and rectal measurements. Independent post-edit clinical readings remain unavailable.}
 \label{tab:sup-taskrules}
 \footnotesize
 \begin{tabular}{@{}p{0.23\textwidth}p{0.33\textwidth}p{0.38\textwidth}@{}}
 \toprule
 Tumor and prediction task & Required reference or evidence & Candidate policy\\
 \midrule
 Adult-type diffuse glioma, WHO grade & Recorded grade and tissue subregions. Molecular features can determine grade~4~\cite{louis2021cns}. & Try a core boundary or intralesional site. In the T1c evaluation, recheck enhancement and necrosis, their relative quantities and measurable contrast.\\[2pt]
 Adult-type diffuse glioma, IDH status & Measured molecular label. An additional T2--FLAIR mismatch assessment has a restricted lower-grade glioma context~\cite{patel2017mismatch}. & The earlier evaluation used shared T1c proxies. To evaluate a mismatch-aware edit, use co-registered T2 and FLAIR with interpretable findings.\\[2pt]
 Prostate lesion, PI-RADS v2.1 & Lesion and zone, adequate diffusion and T2 imaging, and contrast assessment when conditional scoring requires it~\cite{turkbey2019pirads}. & Preserve zone and reassemble the score from paired measurements. Use the size threshold only for the specified morphology or diffusion category.\\[2pt]
 Prostate adenocarcinoma, ISUP Grade Group & Pathological Grade Group and correspondence of the sampled focus~\cite{epstein2016isup}. & Keep the targeted lesion and its measured diffusion phenotype. Record what image evidence can be checked separately from histology.\\[2pt]
 Untreated rectal adenocarcinoma, local MRI T category & High-resolution T2 evidence of deepest invasion, muscularis propria, peritoneum and relevant adjacent structures~\cite{esgar2026primary}. & Prefer interior or tangential sites away from the deepest invasion. Preserve the assigned invasion category and required interfaces.\\[2pt]
 Untreated rectal adenocarcinoma, MRI mesorectal fascia involvement & Nearest qualifying focus to the fascia, including appropriate extramural or irregular tumor foci. Smooth nodes alone do not qualify~\cite{esgar2026primary}. & Protect the nearest interface and recompute the minimum distance in millimeters. A switch across the applicable 1-mm boundary invalidates reuse of the original imaging label.\\
 \bottomrule
 \end{tabular}
\end{table*}

For a realized-set comparison we held the site and absolute dose
fixed and required both signed 1-mm interior candidates to pass.
The original patients served as their own reference. In grades
2/3/4, 24/19/43 patients qualified. Choosing the positive
direction for everyone changed the between-patient entropy
variance by $+2.81/+1.41/+1.13$\%, respectively. Choosing the
negative direction yielded $-4.08/+1.24/+1.54$\%.
Grade-2 mean changes were $-0.0313$ and $-0.0353$ bits.
These empirical signs concern the same prescribed millimeters
without an equal-mean constraint.

We also retained the requested increase when reporting finite
draws. With all 20 grade-3 training patients, cap 2 mm, and a
requested 10\% increase, the closest feasible expected increase
at the original mean was approximately 0.00179\%. Drawing one
version per patient with seed 71251 gave one nonidentity version,
an observed increase of $-0.00124$\% and a mean shift of
$+0.00000583$ bits. The feasible expectation is limited by the
candidate pool. The realized draw also varies with the sampled versions.

\section{Endpoint-specific rules for candidate assessment}
\label{sup:profiles}
Paired measurements depend on the organ, target endpoint,
label provenance and timing of MRI.
An admissible candidate enters the pool only for the requested
endpoint. If a check fails, a smaller displacement or a different
location can be proposed and measured. Missing measurements
remain explicit. Table~\ref{tab:sup-taskrules} specifies six
profiles. The earlier T1c experiment evaluated the shared checks
for grading and IDH using classifiers tested on original patients.
The release cohort uses the published grade field, includes some
other glioma entities, and was not pathologically readjudicated.

A constructed control supplied the same synthetic measurements for both
rectal MRI endpoints. With preserved invasion interfaces and mrT3 before and
after an edit, a qualifying focus moved from 2.2 to 0.7 mm from
the mesorectal fascia. This candidate was admitted for local
MRI T category and returned for regeneration for fascia involvement.

\section{Patient-level and cohort selection on T1c}
\label{sup:routing}
The pooled and shuffled fixed-pool controls at $\rho=1$ gave test macro recall/AUROC of 64.53/79.15 and 61.97/75.73 for grade, and 70.33/78.02 and 77.47/76.92 for IDH, respectively (percent).
We took the intersection of the released grade and IDH labels before processing. Training WHO grade counts were 25/20/42 and IDH wild-type/mutant counts were 44/43. The common test cohort had 8/6/13 and 13/14, respectively. Each of the 87 training patients contributed 12 requests. All four augmentation policies used the same 633 eligible images and the same 87 originals as the reference for computing moments. All 87 had an eligible edit, so every fixed selection contained 87 nonidentity images. $D=2$\,mm caps the requested displacement. The largest measured boundary displacement among selected candidates was approximately 2.007\,mm.

The independent policy compared only one patient's eligible records. The pooled policy minimized the moment loss (Sec.~\ref{sup:moments}) across all 87 patients. The true-class and shuffled-class policies minimized the same loss in their respective training groups. The latter permuted the grouping labels while retaining group sizes. The loss was evaluated afterward in each \emph{true} class (Table~\ref{tab:sup-route-moments}). Repeating originals preserves both moments and provides an exposure-matched classifier reference. True-class and pooled selections agreed on 81/87 grade versions and 84/87 IDH versions. True and shuffled selections agreed on 81/87 and 83/87, respectively. This limits the number of training patients for whom exchanging the grouping variable could affect the classifier.

\begin{table}[t]
\centering
\caption{Training-class changes under independent and true-class choices from identical finite candidate pools. $\Delta\mu$ is measured in bits and $r=V_A/V_0$ has target 1. Each patient has equal weight.}
\label{tab:sup-route-moments}
\footnotesize
\setlength{\tabcolsep}{3.2pt}
\begin{tabular}{lrrrrr}
\toprule
 & &\multicolumn{2}{c}{Independent}&\multicolumn{2}{c}{True class}\\
\cmidrule(lr){3-4}\cmidrule(lr){5-6}
True class & $n$ & $\Delta\mu$ & $r$ & $\Delta\mu$ & $r$\\
\midrule
Grade 2 &25&$-.02660$&1.00705&$-.01163$&1.00941\\
Grade 3 &20&$-.01442$&1.00462&$-.00613$&1.00223\\
Grade 4 &42&$-.01360$&1.01430&$-.00449$&1.00219\\
IDH wild type &44&$-.01450$&1.00962&$-.00464$&1.00210\\
IDH mutant &43&$-.02062$&1.02129&$-.00921$&1.00626\\
\bottomrule
\end{tabular}
\end{table}

For both tasks, each of the five policies used the original training supervision and three seeds, yielding 30 fitted models. The test recall difference for true versus pooled selection was $-4.17$ percentage points for grade (paired 95\% interval $[-12.50,0.00]$) and $+3.30$ for IDH ($[-7.97,14.29]$). Compared with shuffled assignment the differences were $-1.60$ ($[-12.50,6.09]$) and $-3.85$ ($[-11.54,0.00]$). The intervals resample the same test patients within their true classes and condition on the trained ensembles. This post hoc comparison uses one label permutation and does not estimate variation across permutations or institutions.

\paragraph*{Cross-modal resampling with T1c fields}
For case 883 the original T1c, T2-weighted and FLAIR volumes and the label map had the same $240\times240\times155$, 1-mm grid and affine. We applied the two 1-mm inverse maps computed on T1c in the earlier single-patient comparison to all three contrasts. The boundary edit changed 162 T2 and 153 FLAIR voxels inside the original lesion by at least 0.02 of each modality's fixed original intensity window. For the internal edit the counts were 128 and 75. All three images and the mask were identical to their originals outside each map's support. This analysis assessed cross-modal resampling. Validation of a T2--FLAIR mismatch sign requires a lesion with interpretable findings and an independent clinical reading.

\section{Organ-specific evidence on public images}
\label{sup:organ-validation}
\paragraph*{Prostate sample and pairing}
We selected 48 patients by a fixed hash from PI-CAI examinations with a single eligible expert-outlined lesion linked to its clinical row~\cite{saha2022picaidata}. The sample contained 24 cases from each of two centers, 47 targeted-biopsy and one prostatectomy reference, and pathological Grade Groups 2/3/4/5 in 28/12/6/2 patients. Original routine PI-RADS ratings were 3/4/5 in 1/17/30. The public annotation documentation states that the routine ratings span different PI-RADS editions. Individual version, component readings and paired post-edit expert ratings were unavailable.

We applied a common local field to the native T2, ADC and high-$b$ grids. To assess transfer of the screening rules, we tested fixed signed requests of 1.5 and 3\,mm at interior, major-axis margin and orthogonal-margin locations. Zero displacement reproduced all 48 originals. Two zone estimates supported the same assignment in 34 cases (15 peripheral, 19 transition). A size measurement on the corresponding sequence was available in 408/576 edits and a paired size and diffusion measurement in 405. Seventeen of 408 size pairs crossed 15\,mm across eight patients. None of 321 pairs crossed after requiring both measurements to clear the threshold by a native pixel diagonal. This sensitivity analysis assesses uncertainty due to grid resolution.

The primary proxy required the same zone on both versions, lesion median ADC within 5\% of baseline and an absolute change of at most 0.10 in the high-$b$ lesion-to-reference median ratio. The reference was the 2--12\,mm same-zone ring. The two released AI zone maps each had to assign at least 60\% of target voxels to the same zone. Within-examination ADC changes accommodate nonuniform stored scales. These research tolerances lack test--retest calibration. Paired counts were 355 both stable, 15 size only changed, 34 diffusion only changed and one both changed. The 49/405 discordance rate was 12.1\% (patient-cluster bootstrap 95\% interval 5.9--19.7\%). At tighter (2.5\%, 0.05) and wider (10\%, 0.20) tolerances, diffusion-only findings numbered 111 and five. The complete PI-RADS v2.1 and externally calibrated ISUP imaging checks were evaluable for 0/576. Pathological Grade Group was available for the original lesion in all 48 patients.

\paragraph*{Finite version choice within true pathological Grade Group}
\begin{figure*}[t]
\centering
\includegraphics[width=.76\textwidth]{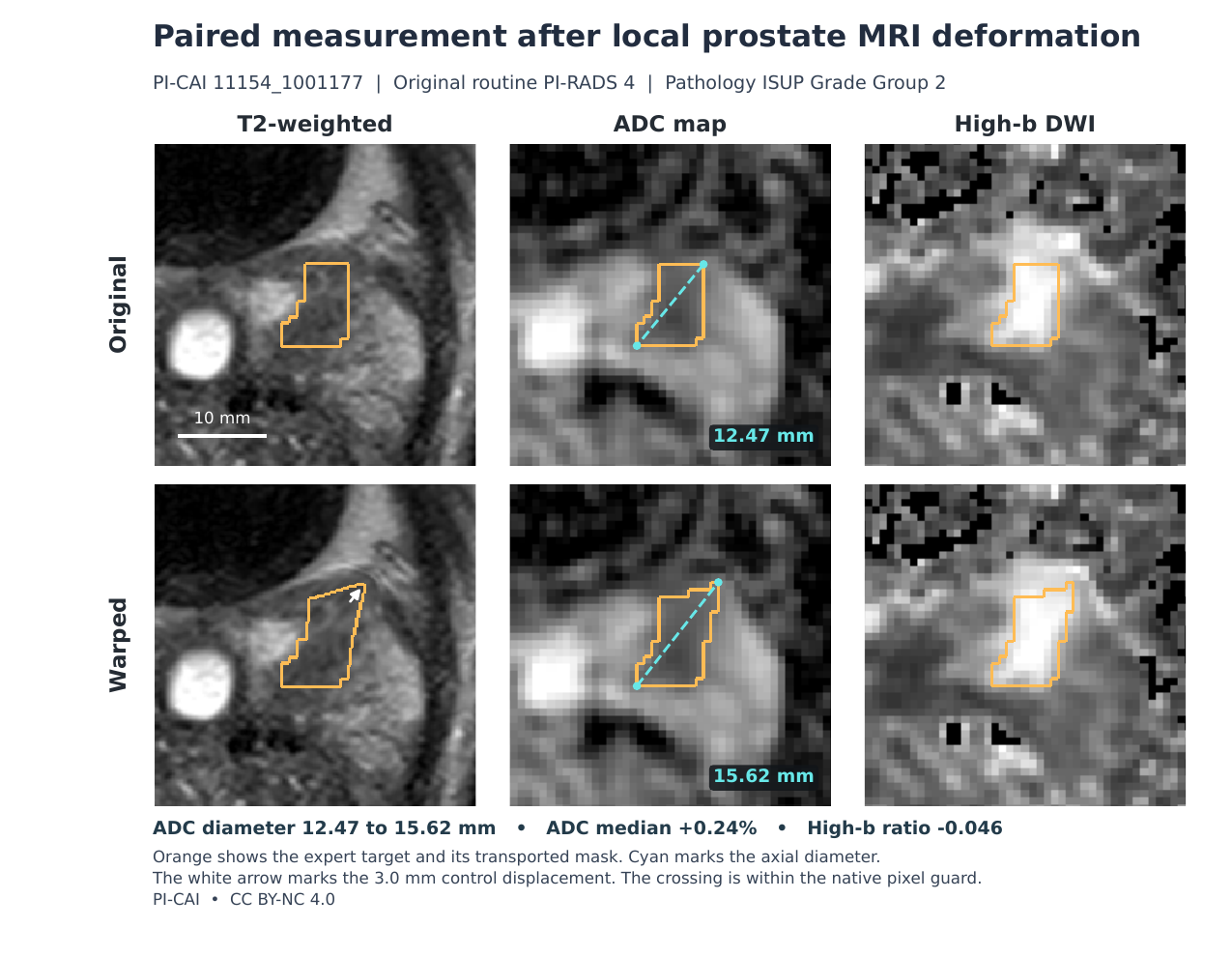}
\caption{One PI-CAI patient with original routine PI-RADS 4 and biopsy Grade Group 2. A 3-mm margin request changed the axial ADC mask diameter from 12.47 to 15.62\,mm. The lesion median ADC changed by 0.24\% and the high-$b$ lesion-to-reference ratio by $-0.046$. This threshold crossing was within the grid-resolution guard. Orange contours show the original expert target and its transported mask. Images adapted from the PI-CAI consortium, CC BY-NC 4.0~\cite{saha2022picaidata}.}
\label{fig:sup-prostate}
\end{figure*}

We used the measurable diffusion proxy alone to form the eligible pool. The T2 texture descriptor for each patient averaged slice entropies weighted by the number of lesion voxels per slice (Sec.~\ref{sup:moments}). The two policies used identical candidates and reverted the same patients to their originals when the pool was empty (Table~\ref{tab:sup-prostate-moments}). The class sizes for Groups 4 and 5 were six and two. No prostate classifier was fit.

\begin{table}[t]
\centering
\caption{Realized training-set moments in the PI-CAI diffusion-proxy experiment. $n_0$ is the number with no eligible candidate. Each patient contributes one version, including fallbacks. Columns report variance ratio (target 1) and mean difference in bits.}
\label{tab:sup-prostate-moments}
\footnotesize
\setlength{\tabcolsep}{3pt}
\begin{tabular}{lrr rrrr}
\toprule
 & & &\multicolumn{2}{c}{Independent}&\multicolumn{2}{c}{True class}\\
\cmidrule(lr){4-5}\cmidrule(lr){6-7}
Group & $n$ & $n_0$ & $V_A/V_0$ & $\Delta\mu$ & $V_A/V_0$ & $\Delta\mu$\\
\midrule
2 &28&6&1.1083&$-.1474$&1.0179&$-.0287$\\
3 &12&5&1.1794&$-.1518$&1.0640&$-.0954$\\
4 &6&2&1.0538&$-.1140$&0.9530&$-.0403$\\
5 &2&1&1.3682&$-.0928$&1.1451&$-.0383$\\
\bottomrule
\end{tabular}
\end{table}

\paragraph*{Pretreatment rectal MRI}
The DTAV release contains a sagittal raster image for each of 212 patients and tumor outlines~\cite{shen2023dtavdata}. We selected the first 32 patient IDs under a fixed hash. The primary analysis retained 27 whose RGB channels were identical. The remaining five had colored annotations outside the target and were handled separately. The release provides neither a patient-level physical affine nor consecutive slices. We measured edits of $\pm1,\pm2,\pm3$ pixels at the lesion interior and boundary. All 324 primary candidates showed a signal change. All 162 interior versions preserved the binary tumor outline at every pixel, and all 162 boundary versions changed it. In one case, a $+3$-pixel interior request visibly changed 328 tumor intensity centers and zero mask pixels. At the boundary the same dose changed 32 mask pixels. The outlined tumor does not identify muscularis penetration or the closest qualifying focus to the mesorectal fascia.

\paragraph*{Sensitivity to colored overlays}
The five excluded rasters had unequal color channels at 24,688--26,068 pixels per image. The nearest such pixel was at least 116 pixels from the target. After verifying that the contour, interpolation neighborhoods and measured texture region were disjoint from all overlays, we repeated the test in one channel. All 30 interior edits kept the mask fixed and all 30 boundary edits changed it. These 60 additional candidates are excluded from the primary denominators.

\paragraph*{Three-dimensional specimen control}
In five surgically resected specimens imaged after neoadjuvant therapy~\cite{fouto2026specimens}, a T2 echo and a low-$b$ diffusion image shared a verified 0.5-mm isotropic grid. Tumor and muscularis outlines were available on selected planes. We placed compact fields on the lesion interior or margin, used a 2.5-mm through-plane support radius and requested $\pm0.25,\pm0.5,\pm0.75$\,mm. Of 60 requests, 12 had insufficient interior width, 48 were resampled and 46 passed geometry and visibility. Four interior requests also met the protected-margin checks on the annotated sections. Unannotated sections were retained as unknown. Neither the specimen study nor DTAV supplies a complete baseline clinical reference for mrT or mrMRF. Such cases supply no eligible variant for those clinical tasks and contribute no task-class variance estimate.
In specimen 006, a $+0.5$-mm internal edit changed 223 T2 voxels and 225 diffusion voxels over nine planes. On the single annotated tumor plane within this support, the minimum clearance was 0.764\,mm and both the tumor and muscularis masks were unchanged. Eight affected planes lacked tumor outlines. Across specimens we evaluated 72 candidate--tumor-plane and 66 candidate--muscularis-plane combinations, representing seven and six distinct specimen sections, respectively. All 324 measured pretreatment candidates and all 48 resampled specimen candidates lacked sufficient evidence for each full clinical task.

\paragraph*{Positive, negative and indeterminate decision controls}
We specified the expected decisions for 25 constructed measurement pairs before running the common evaluator. All 39 endpoint decisions agreed with their reference. For rectal mrT the 14 decisions were 10 accept, two regenerate and two indeterminate. For mrMRF these counts were five, five and four. Among nine rectal pairs decidable for both targets, both accepted three, mrT alone rejected one, MRF alone rejected four and both rejected one. For example, qualifying extension to 1.00\,mm from the fascia switches the baseline negative MRF label even when mrT stays at T3. The controls also distinguished smooth nodes from qualifying disease. PI-RADS had three accept, four regenerate and one indeterminate decision. The three ISUP controls had one of each. These outcomes test the implementation on known inputs. Only the real-image studies above inform measurement coverage.

\section{Direct generation under class moment feedback on T1c}
\label{sup:direct}
The earlier WAW-Glioma T1c experiment used the same 87 training patients, two prediction endpoints, MRI checks and class entropy descriptor as the T1c fixed-pool comparison. For each endpoint, each patient contributes one volume equally to the moments of its true training class. The targets are $\mu_*=\mu_0$ and $V_*=\rho V_0$. This study is exploratory on the previously used internal split. We report both prespecified variance multipliers for the original 27 test patients.

\paragraph*{Updating a physical prescription}
We reconstructed anatomical tracks on each patient's original volume. The search can use one boundary track and one interior track, with both signs when feasible. Track ranking used local support, energy and slope limits on unit-control fields independently of outcomes at the three fixed doses used in the earlier study. Given current class moments $\mu,V$, let $\sigma=\sqrt{V_0}$ and $a_i=2(h_i-\mu)/\sigma$. The proposal aims for the entropy
\[
 \widehat h_i=h_i+
 \frac{(\mu_*-\mu)+a_i(V_*-V)/\sigma}{1+a_i^2}.
\]
The fraction is the least-squares solution for a local feature change $b$ against the two residuals, minimizing $(b-(\mu_*-\mu))^2+(a_i b-(V_*-V)/\sigma)^2$. This is a proposal for a simultaneous batch. The objective is evaluated from the actual images after resampling. On an unmeasured ray we use a support-based response estimate. On a previously measured ray we estimate a local response from secant slopes, allowing additional coverage of untested positions on the feasible interval.

Each patient can request one new deformation per round for nine rounds. When no eligible edit has been found, previously untested directions have priority. An accepted version is compared within the same target arm only. After each round the solver allows up to twelve coordinate sweeps over the verified versions to decrease the class loss. Identity is used while a patient has no eligible nonidentity. Once a visible eligible edit exists, that patient contributes a nonidentity. All proposals use the original image and label map as the source, so repeated trials do not resample an already edited image. Measurements are reused only for identical patient, track, direction and displacement requests.

\paragraph*{Geometric admissibility and dose}
For each signed unit track the physical limit takes account of control energy, control slopes, maximum field gradient, adjacent field slopes and cell Jacobians. The local control magnitude is also bounded by 0.33 times its own support radius. Support radii up to 9\,mm in the WAW experiment imply a control-point bound of 2.97\,mm. The cohort target is specified in class moments, with physical dose limits set for each track. A physical trial is accepted only after the visibility, topology and T1c evidence checks. The results are conditional on the finite proposal budget.

\paragraph*{Equal-budget comparison}
The target-blind continuum control uses the same anatomical tracks, admissible domains, nine trials per patient, resampling and eligibility rules as direct feedback. It covers the signed tracks in a deterministic patient-specific order and uses a rotated golden-ratio sequence within the local domain, with seed 20261124. Its proposed doses are independent of the true class, the target variance ratio and the currently measured class residual. For each endpoint and target it selects from the resulting measured images using the same class objective. The earlier fixed-pool comparator used different track ranking and up to twelve prespecified doses across sites per patient. Across the four endpoint--target runs, each strategy made 3,132 proposal requests. Reuse across conditions reduced the number of distinct deformations evaluated to 783 for blind proposals and 1,831 for feedback. The comparison matches per-patient proposal count in each run.

\paragraph*{Realized finite training distributions}
Table~\ref{tab:direct-measured} reports moments of the selected volume for every original patient, including fallbacks. At $\rho=1$ all 87 patients received edits in each endpoint. At $\rho=1.1$ patient 313 had no admissible version in nine grading requests and contributed the original grade-3 volume. All 87 had an eligible edit for IDH. Changing $\rho$ from 1 to 1.1 changed the chosen prescription and patch for 64/87 patients in each endpoint. Across the four runs, 3,132 feedback requests led to evaluation of 1,831 distinct deformations. Of 2,784 requests following an initial batch, 1,697 required a new image measurement. The largest selected absolute dose was 2.854\,mm.

\begin{table*}[t]
\centering
\caption{Training moments on WAW. For each target $r=\rho$, the direct column reports the generated variance ratio $V_A/V_0$ and mean error $\Delta\mu$ (bits). Blind gives the variance ratio for budget-matched geometry-only proposals followed by class selection. The true mean target for each arm was its original class mean.}
\label{tab:direct-measured}
\small
\begin{tabular}{lr rrr rrr}
\toprule
 & & \multicolumn{3}{c}{Target $r=1.0$} & \multicolumn{3}{c}{Target $r=1.1$}\\
\cmidrule(lr){3-5}\cmidrule(lr){6-8}
True class & $n$ & Direct ratio & Direct $\Delta\mu$ & Blind ratio & Direct ratio & Direct $\Delta\mu$ & Blind ratio\\
\midrule
WHO grade 2 &25&1.00745&$-0.01438$&0.99094&1.05083&$-0.02212$&1.03771\\
WHO grade 3 &20&1.00255&$-0.00644$&1.00147&1.03022&$-0.01273$&1.03146\\
WHO grade 4 &42&0.99897&$-0.00298$&0.99862&1.02927&$-0.01270$&1.03005\\
IDH wild type &44&0.99812&$-0.00426$&0.99794&1.02546&$-0.01412$&1.02453\\
IDH mutant &43&1.01162&$-0.01151$&1.00615&1.05765&$-0.01726$&1.05336\\
\bottomrule
\end{tabular}
\end{table*}

\begin{figure*}[t]
\centering
\includegraphics[width=.93\textwidth]{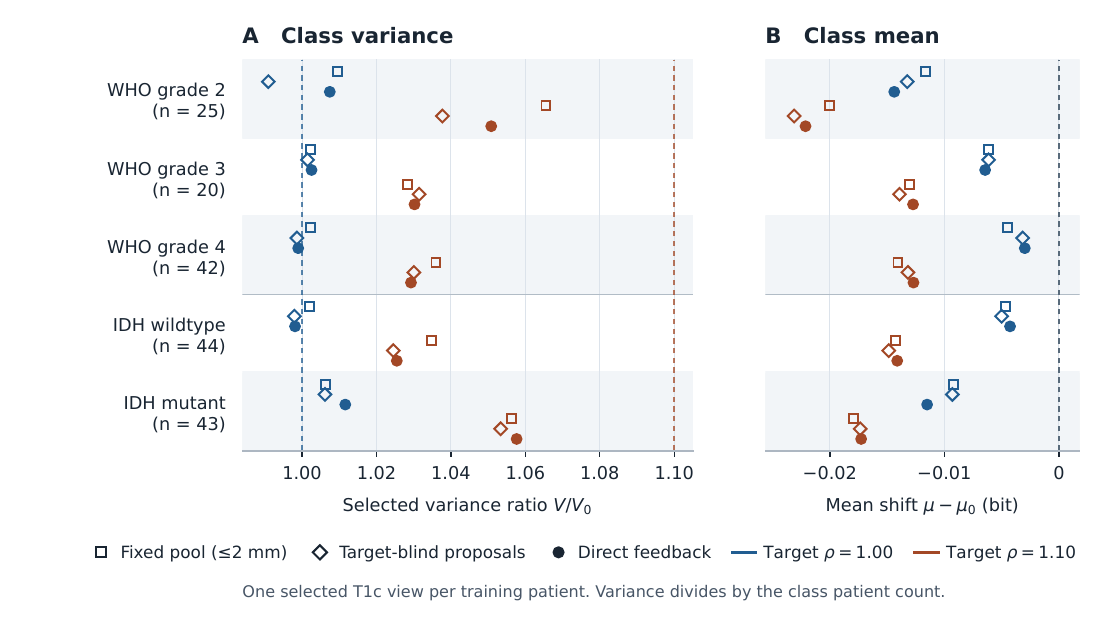}
\caption{Between-patient moments measured on the original and generated training images. Each algorithm uses one output per training patient within each true task class. The fixed-pool comparator, target-blind continuous proposals and feedback-guided proposals share the moment objective.}
\label{fig:sup-direct-targets}
\end{figure*}

For each true class, evaluating both sets of generated images against both targets gave the smaller loss to the matched target in all ten comparisons. Against the equal-budget control, direct generation gave a smaller joint loss for two of five classes at $\rho=1$ and three of five at $\rho=1.1$. The five-class mean losses were 0.000471 versus 0.000370 and 0.005122 versus 0.005557, respectively. Figure~\ref{fig:sup-direct-targets} shows the measured moment changes. We computed the maximum mean attainable when selecting one measured eligible edit per patient, using the original for empty pools. For every class and both targets, this maximum lay below the original mean. For feedback-guided proposals the gaps ranged from 0.00298 to 0.02007 bits. The bound applies to the measured pool from the nine trials in each run. For the half-original, half-selected training exposure at $\rho=1.1$, variance increases were 1.28--2.92\%.

\begin{figure*}[t]
\centering
\includegraphics[width=.80\textwidth]{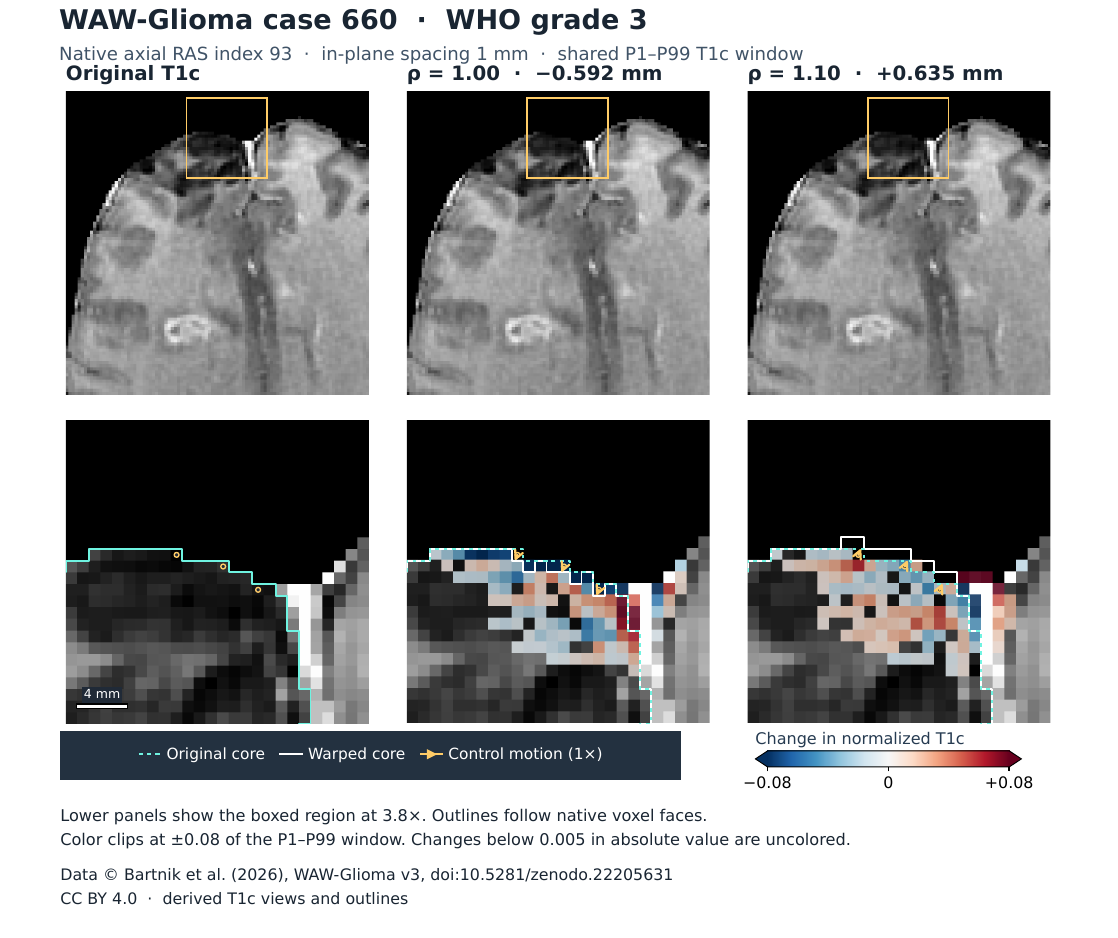}
\caption{Two class targets applied to training case 660. The top row shows the same portion of the original axial T1c plane and its two deformations. The boxes locate the lower panels, shown at the same 3.8-fold magnification. Native voxel faces delimit the tumor core. The color overlay is the change in original-window-normalized T1c, clipped at $\pm0.08$. Arrows are drawn at physical scale. The changed boundary request and the measurable image difference illustrate target responsiveness for this patient. Derived from Bartnik et al., WAW-Glioma v3, CC BY 4.0~\cite{bartnik2026waw}.}
\label{fig:sup-direct-660}
\end{figure*}

\paragraph*{Independent reconstruction from source MRI}
For the prespecified grade case 660, changing the variance multiplier reversed the signed boundary request from $-0.59153$ to $+0.63522$\,mm (Fig.~\ref{fig:sup-direct-660}). Case 13, the first eligible case with different prescriptions under the registered case order, changed from a $-0.51801$-mm interior to a $+1.43724$-mm boundary request. Independent reconstruction from the raw T1c, mask and source trajectories reproduced all four fixed patches and label maps voxel for voxel. The largest entropy discrepancy was $2.7\times10^{-15}$ bits. This reconstruction verifies numerical reproducibility. Independent clinical readings were unavailable.

\paragraph*{Paired original-patient predictions}
The 87/30/27 comparison included 18 previously fitted models for repeated originals, independent choice and fixed-pool-$1.0$ selection, with verification of their predictions. The 36 additional models comprised six each for ordinary affine augmentation and fixed-pool-$1.1$ selection and twelve each for direct and target-blind generation. Table~\ref{tab:sup-direct-pair} compares equal proposal budgets on the original test patients. This earlier T1c analysis used 5,000 class-stratified paired patient bootstrap draws conditional on its three-seed probability ensembles.

\begin{table*}[t]
\centering
\caption{Direct minus target-blind generation on the same 27 test patients, in percentage points with paired 95\% intervals. Both arms used the original training labels and the same final class loss.}
\label{tab:sup-direct-pair}
\small
\begin{tabular}{lrrr}
\toprule
Endpoint & Target $\rho$ & Macro recall & Macro AUROC\\
\midrule
WHO grade & 1.0 & $-2.56$ $[-7.69,0.00]$ & $+4.41$ $[-2.29,12.37]$\\
WHO grade & 1.1 & $+2.56$ $[0.00,7.69]$ & $+0.95$ $[-3.23,4.94]$\\
IDH & 1.0 & $+7.14$ $[0.00,17.86]$ & $-4.95$ $[-16.48,3.85]$\\
IDH & 1.1 & $0.00$ $[0.00,0.00]$ & $+6.04$ $[-2.75,17.03]$\\
\bottomrule
\end{tabular}
\end{table*}

\section{Separate BraTS technical control}
\label{sup:hg0015}

The earlier BraTS 2012 example
HG0015~\cite{menze2015brats} used a local 2 mm outward request
at a matched arc. The original target mask measured 72.310 mL
on its 1 mm grid. A synthetic volume label records the nearest
integer mL, giving original label 72 with interval
$[71.5,72.5)$ mL. The segmentation rule requires aligned image
and labels, preserved target connectivity and a discrete target
mask change. The volume-label rule imposes the additional
volume condition.

On the original 15-slice wall template, the 2 mm request
had trajectory energy 7.546 mm, above the 4 mm constraint.
Both rules selected 1 mm. A 43-slice matched-wall template
with a longer taper reduced the 2 mm request's energy to
3.520 mm, with peak measured contour shift 1.954 mm.
The long-track requests of 2, 1 and 0.5 mm produced 72.761,
72.502 and 72.310 mL, respectively. The segmentation rule
retained 2 mm. The two larger requests rounded to 73 mL,
and at 0.5 mm the discrete segmentation remained unchanged.
The volume rule therefore selected the original. Across the
24 original requests, segmentation retained, reduced and
reverted 6/12/6 cases, with corresponding counts 4/8/12 for
the volume rule. Including the three longer requests gives
27 candidates and 54 paired decisions. The constructed label
isolates the effect of task constraints from geometry.

\paragraph*{Dose and number of disjoint arcs}
On the same HG0015 scan, a separate factorial comparison matched the same
15 active planes across one, three or five disjoint arcs with three controls
per arc and plane. Outward and inward requests at 0.5, 1, 2 and 4 mm gave
24 volumes. The respective largest measured edge shifts in the five-arc
condition were 0.490, 0.980, 1.960 and 3.921 mm. At 0.5 mm the discrete
mask remained identical. At 1 mm all six combinations passed the original
geometric acceptance criteria, although an additional audit found one new
discrete cavity in each inward version. All six 2-mm settings exceeded the
trajectory energy budget on this template. All six 4-mm settings exceeded
the dense layer-slope limit as well (observed 1.242--1.796 mm/mm).
Five-arc 4-mm outward and inward action changed the target volume by
$+2.873$ and $-2.744$ mL. These stress-test results characterize one
anatomy and one axial taper. The grade and IDH experiments used the
admissible candidates of their own cohort.

\FloatBarrier
\clearpage
\appendices
\setcounter{equation}{0}
\renewcommand{\theequation}{\thesection\arabic{equation}}
\renewcommand{\theHequation}{\theHsection.\arabic{equation}}
\newtheorem{proposition}{Proposition}
\section{Imaging Foundations, Deformation Geometry, and Within-Class Statistics for Augmenting MRI Slice Sequences}
\label{app:math}

The imaging examples below use the acquisition and measurements of the grading study. The deformation and moment bounds state their hypotheses explicitly so that they can be applied to another ordered slice sequence when those hypotheses hold.

\subsection{Image Contrast and Arc Selection}
\label{app:image-evidence}

\paragraph*{T2-weighted contrast}
An ideal spin echo gives $S\propto c\rho(1-e^{-\mathrm{TR}/T_1})e^{-\mathrm{TE}/T_2}$~\cite{hornakMRI}.
Longer $T_2$ increases signal at fixed repetition and echo times ($\mathrm{TR}$, $\mathrm{TE}$), gain $c$, proton density $\rho$, and $T_1$.
We therefore measure local relative contrast within scans.
We spatially resample released, reconstructed and coregistered WAW-Glioma v3 T2WI and masks~\cite{bartnik2026waw}.
The clinical table supplies integrated diagnoses and WHO CNS5 grades based on histology and available molecular findings~\cite{bartnik2026waw,louis2021cns}.
Augmented versions inherit recorded grades for training.
Manual multimodal masks identify necrotic core, FLAIR abnormality and enhancing tumor~\cite{bartnik2026waw,menze2015brats}.
Annotated interfaces require contrast across the boundary on original T2WI.
Kinoshita et al. studied T2 texture by grade in WHO grade 2 and 3 gliomas, motivating within-label heterogeneity analysis~\cite{kinoshita2016texture}.
Regrading after an isoline edit requires independent pathological evidence.

\paragraph*{Patient window and texture levels}
Set $J=(I-L)/(U-L)$ with P1 and P99 $L<U$ of finite nonzero original intensities.
On identical finite nonzero support, $I'=aI+b$ with $a>0$ preserves ranks and transforms linearly interpolated quantiles as $Q'_p=aQ_p+b$, giving $J'=J$ there.
Spatial bias can alter local contrast.
Arc selection uses unclipped $J$. For entropy, apply the original window to every version and clip to $[0,1]$ before quantization.
Per principal-lesion label, volume-wide P25, P50 and P75 of unsmoothed $J$ set gray levels.
Gaussian scale-space smoothing attenuates fine spatial variation~\cite{koenderink1984structure}.
We trace within-label levels after axial smoothing at the study scale $\sigma=0.8$\,mm and verify unsmoothed contrast.
The registered 1-mm grid specifies sampling. Native resolution, partial-volume averaging and interpolation limit localization~\cite{bartnik2026waw,greenspan2002resolution}.

\paragraph*{Paired contrast}
Sample $J_i^\pm$ at $\pm2$\,mm along in-plane normals. Valid pairs respect tissue support and prescribed labels, which order mask boundary sides.
With side medians $m_\pm=\operatorname{med}_i J_i^\pm$, set $D=\operatorname{med}_i(J_i^+-J_i^-)$ and $M=1.4826\,\operatorname{med}_{i,\pm}|J_i^\pm-m_\pm|$.
Visibility requires $|D|\ge\max(0.025,0.60M)$, at least $80\%$ valid pairs and at least $75\%$ sign agreement with $D$ among them.
For standard normal $Z$ and $q\ge0$, $\Pr(|Z|\le q)=2\Phi(q)-1$, giving $1/\Phi^{-1}(0.75)\approx1.4826$.
The factor recovers common scale $\sigma$ from pooled population MAD for normal marginals with separate centers~\cite{rousseeuw1993mad}.
The cutoffs are fixed visibility criteria. The standard error of $D$ depends on paired-difference sampling.

\paragraph*{Five-slice arc selection}
Each window fixes a layered directed graph of screened arcs by group (outer boundary, interface label pair or texture label).
Edges require bidirectional nearest-sample proximity and coverage and matching T2 contrast signs (lesion minus background, higher minus lower label, or same-level texture with sign flipped when pairing reverses sample order).
Cost $C$ combines median and farthest distances and center shift.
Set $r(v)=\min(255|D_v|,100)$, $F_1(v)=r(v)$, and for $k=2,\ldots,5$ use
\begin{equation*}
 F_k(v)=r(v)+\max_{u\to v}[F_{k-1}(u)-C(u,v)],
\end{equation*}
with $\max\varnothing=-\infty$. The last edge and vertex fix the increment, so the best predecessor prefix suffices~\cite{bellman1952dynamic}.
A complete path exists exactly when the terminal maximum is finite. Backtracking gives the graph's additive optimum.
On this fixed graph, hypothetical score changes bounded by $\varepsilon$ per path preserve the winner if its original lead over the runner-up exceeds $2\varepsilon$, the maximum lead reduction.
We recheck the path on source T2WI and masks. Optical flow was examined separately.
Beam search places controls. The cohort objective selects versions.

\subsection{Line Geometry and Through-Plane Coupling}
\label{app:layer-coupling}
Let a local branch of a source contour be given by $F(x_1,x_2,s)=0$ with $F\in C^1$. In the chart, suppose $|F_{x_1}|\ge m>0$ and $|F_s|\le M$. The implicit function theorem gives $x_1=\phi(x_2,s)$ with $\partial_s\phi=-F_s/F_{x_1}$~\cite[Thm.~9.28]{rudin1976principles}. At fixed $x_2$, the mean value theorem gives $|\phi(x_2,s')-\phi(x_2,s)|\le(M/m)|s'-s|$ along a segment within the chart. This regularity supports pairing along a single branch. Discrete arc matching requires the checks in Sec.~\ref*{main-sec:t2wi-multiline-method} of the main manuscript, especially near branch changes.

The principal 26-connected component occupies an interval of source slices, since a path between its extremes changes index by at most one per step. An occupied slice may lack an eligible arc.

For a bounded planar region $\Omega$ with $C^1$ boundary and smooth compactly supported $v$, let $\Phi_t(x)=x+tv(x)$. For small $|t|$, $\operatorname{Lip}(tv)<1$ gives injectivity and $\det(I_2+tDv)>0$. Change variables in $A(t)=|\Phi_t(\Omega)|$, differentiate the determinant at zero, and apply the divergence theorem~\cite{allaire2004shape} to obtain
\begin{equation}
 \label{eq:app-area-variation}
 A'(0)=\int_\Omega \operatorname{div}v\,dx
      =\int_{\partial\Omega} v\cdot n\,d\ell .
\end{equation}
At an internal interface, opposite outward normals give opposite contributions to the adjoining regions. For differentiable intensity $I$ and $I_t=I\circ\Phi_t^{-1}$, differentiating $I_t(\Phi_t(x))=I(x)$ gives the fixed-coordinate derivative $\partial_t I_t|_{t=0}=-\nabla I\cdot v$. These formulas relate the direction of the displacement to area transfer and local intensity change. Probes remeasure finite edits.

For voxel index vectors $j,k$ on parallel planes, the separation is $h=|\nu^\top A(j-k)|$, where $\nu$ is the unit slice normal and $A$ is the voxel-to-world affine's linear part in millimeters~\cite{niftiGeometry}. Differencing cancels translation and projection removes in-plane offsets. We reorient the coregistered 1-mm WAW grid to axis-aligned RAS.

Write $\gamma_{zk}=w_{zk}/h_{zk}$ for a matched trajectory $a$ in main-text Eq.~\mainequationref{eq:t2wi-layer-coupling}. On $0<h<R$, $w(h)=(1-h/R)^2$ and $1/h$ are positive and strictly decreasing, as is their product. The weights $w(h)$ and $w(h)/h$ vanish for $h\ge R=5$\,mm.

\begin{proposition}
\phantomsection
\label{prop:trajectory-bound}
For a chain $P$ of distinct positive-weight edges on trajectory $a$ from $i$ to $j$,
\begin{equation*}
 \|d_{a,j}-d_{a,i}\|_2\le \sqrt{E_a(d)}
   \left(\sum_{(z,k)\in P}\gamma_{zk}^{-1}\right)^{1/2}.
\end{equation*}
\end{proposition}
\begin{IEEEproof}
The triangle inequality bounds the endpoint difference by the sum of the edge norms. Write each summand as $\gamma_{zk}^{-1/2}\sqrt{\gamma_{zk}}\|d_{a,z}-d_{a,k}\|_2$ and apply Cauchy--Schwarz. The weighted squared differences along $P$ sum to at most $E_a(d)$.
\end{IEEEproof}
An adjacent chain gives main-text Eq.~\mainequationref{eq:local-bound}, and one positive edge gives $\sqrt{E_a(d)/\gamma_{zk}}$. A chain can link endpoints at distance at least $R$. For two displacements of norm at least $b>0$, the cosine law gives $2b\sin(\theta/2)\le\|d_{a,i}-d_{a,j}\|_2$. A chain bound below $2b$ thus limits their angle $\theta$, which is defined only for nonzero displacements.

\subsection{Joint Solving and Regularity of the Displacement}
\label{app:joint-field}
The local affine moving-least-squares fit~\cite{schaefer2006image} weights nearby controls more strongly by inverse squared distance, with a distance floor and a small ridge penalty on the affine slope. The normal matrix depends on the sites and query, and its right-hand side is linear in the input vectors. Eight peripheral zero-displacement anchors restrain drift. Rasterizing unit responses with compact tapering and protection constraints gives the basis sampled in $H_z$. Continuity extends any nonzero realized anchor displacement to a neighborhood.

For a partition of the controls into $A$ and $B$, the matrix in main-text Eq.~\mainequationref{eq:t2wi-joint-system} is block diagonal in that ordering precisely when $H_z[A,B]$ and $H_z[B,A]$ vanish. Each block then contains only the coefficients of its own group. If $H_z$ is invertible, $C_z=H_z^{-1}D_z$ is unique. Applying the spectral norm of $H_z^{-1}$ columnwise at fixed $H_z$ gives $\|\Delta C_z\|_F\le\|\Delta D_z\|_F/\sigma_{\min}(H_z)$. Supports may still overlap away from the anchors, and total-field checks or the cohort loss can couple choices.

In a rectangular cell, $u_z=v_0+v_1x_1+v_2x_2+v_{12}x_1x_2$ has gradient columns $v_1+v_{12}x_2$ and $v_2+v_{12}x_1$. The gradient is a convex combination of its four one-sided corner values, whose largest spectral norm bounds the cell. The mixed coefficient $\det(v_{12},v_{12})=0$ makes $\det(I+Du_z)$ affine and minimized at a corner. Integrating along segments cell by cell gives a Lipschitz bound, including for the zero extension when boundary values vanish. The difference of adjacent fields is bilinear on their common grid refinement, so convexity bounds its norm by the largest vertex norm.

\begin{proposition}
\phantomsection
\label{prop:field-invertibility}
Suppose the continuous slice fields on $\mathbb R^2$ satisfy $\operatorname{Lip}(u_z)\le L<1$. Let $u_s$ be their linear interpolation in $s$. Then $T_s(x)=x+u_s(x)$ is a bi-Lipschitz bijection on each plane and $(x,s)\mapsto(T_s(x),s)$ is injective. If $\|u_{z+1}-u_z\|_\infty\le K(s_{z+1}-s_z)$ at each interval, then $\|u_{s'}-u_s\|_\infty\le K|s'-s|$.
\end{proposition}
\begin{IEEEproof}
Convex interpolation preserves $L$. Within an interval, the change in $u_s$ is the adjacent-field difference times the change in interpolation weight. Summing the bounds across intervals yields the bound in $s$. The triangle and reverse triangle inequalities give
\begin{equation*}
 (1-L)\|x-x'\|_2
 \le \|T_s(x)-T_s(x')\|_2
 \le (1+L)\|x-x'\|_2 .
\end{equation*}
For every $y\in\mathbb R^2$, the contraction $x\mapsto y-u_s(x)$ on the complete plane has a unique fixed point solving $T_s(x)=y$~\cite{behrmann2019invertible}. The stack preserves $s$, so plane-wise injectivity implies stack injectivity.
\end{IEEEproof}
Finite-precision corner checks assess the determinant threshold on sampled planes. The shared Lipschitz bound gives injectivity between planes. With $u_{s_0}=u_{s_4}=0$, the bound in $s$ applied from both ends gives $\|u_s\|_\infty\le K\min(s-s_0,s_4-s)$ for $s_0\le s\le s_4$. For five planes 1\,mm apart with nominal $K=0.95$\,mm/mm, the center-plane displacement has a spatial upper bound of 1.9\,mm. Interpreting the field as tissue motion requires independent evidence.

\subsection{From Displacement to Image Measurements}
\label{app:resampling}
We render once from the original. At output center $y$ in plane $s$, $T_s^{-1}(y)$ in millimeters gives the continuous source index $q$ shared by T2WI and the mask. In-plane bilinear intensity weights are nonnegative and sum to one, mixing gray levels within the four-sample range. Nearest-neighbor sampling at componentwise $\lfloor q+1/2\rfloor$ draws labels from the source and may change small structures~\cite{itkResampling}. By the lower Lipschitz bound in Proposition~\ref{prop:field-invertibility}, inverse residual $r=\|T_s(\hat x)-y\|_2$ bounds inverse coordinate error by $r/(1-L)$.

Along a fixed normal in millimeters, let the reference profile $f$ be differentiable and monotone with $|f'|\ge m>0$. Let $f,\tilde f$ cross a common threshold once each at $t,\tilde t$ in the same interval. If $\|f-\tilde f\|_\infty\le\epsilon$, the mean value theorem gives
\begin{equation*}
 \begin{aligned}
 m|\tilde t-t|&\le |f(\tilde t)-f(t)|\\
 &=|f(\tilde t)-\tilde f(\tilde t)|\le\epsilon .
 \end{aligned}
\end{equation*}
For a fixed deformation the rasterization check compares $f$ read at inverse-mapped probe points on the source with $\tilde f$ read at the probes on the rendered grid.

\subsection{The Area-Weighted Entropy Descriptor}
\label{app:entropy}
The joint histogram uses gray level and local mean~\cite{abutaleb1989entropy}, pairing each lesion center with the mean of its eight in-plane neighbors. For the study setting $B=16$ in main-text Eq.~\mainequationref{eq:slice-patient} and a distribution $p$ over the resulting $16\times16$ bins, every entropy term $-p_\ell\log_2 p_\ell$ is nonnegative~\cite{shannon1948entropy}. With $u_\ell=1/256$ at every bin, concavity of $\log_2$ gives
\begin{equation*}
 \begin{aligned}
 H(p)-8 &=\sum_{\ell:p_\ell>0}p_\ell\log_2(u_\ell/p_\ell)\\
 &\le \log_2\left(\sum_{\ell:p_\ell>0}u_\ell\right)\le 0 .
 \end{aligned}
\end{equation*}
Thus $h=\sum_k\alpha_k H_k$ lies in $[0,8]$ for $\alpha_k=N_k/\sum_\ell N_\ell$. It is the conditional entropy given slice index under lesion-center sampling. Strict concavity of $-t\log_2t$ gives $H(\sum_k\alpha_k p_k)\ge h$, with equality exactly when positive-weight histograms coincide.

For two versions, set both weight and entropy to zero on each empty slice. The weight changes sum to zero, so their contribution to $h'-h$ is $\sum_k(\alpha'_k-\alpha_k)(H_k-4)$. The triangle inequality and $|H_k-4|\le4$ give
\begin{equation*}
 |h'-h|\le
 8\,\operatorname{TV}(\alpha,\alpha')
 +\sum_k\alpha'_k|H'_k-H_k|,
\end{equation*}
where $\operatorname{TV}(\alpha,\alpha')=\tfrac12\sum_k|\alpha'_k-\alpha_k|$. With fixed weights and entropy changes only on $J$, the bound is $8\sum_{k\in J}\alpha_k$ bits, proportional to the lesion mass in those slices.

\subsection{Class-Moment Feedback}
\label{app:feedback}
MHOA motivates class-level entropy targets~\cite{liu2026positive}. With one equally weighted value per patient, $V=n^{-1}\sum_i g_i^2-\mu^2$. Replacing $g_i$ by $g_i+e$ adds $(2g_i e+e^2)/n$ to the raw second moment and $e/n$ to $\mu$. Subtracting the new squared mean gives main-text Eq.~\mainequationref{eq:replace}. With $V^\star=(1+\delta)V_0$, $A=2(g_i-\mu)/n$ and $B=(n-1)/n^2$, main-text Eq.~\mainequationref{eq:mom} becomes
\begin{equation*}
 \frac{(\mu-\mu_0+e/n)^2}{S}
 +\frac{(V-V^\star+Ae+Be^2)^2}{S^2}.
\end{equation*}
For $n\ge2$ this quartic has leading coefficient $B^2/S^2>0$. Its continuity ensures a minimum on the closed interval $[-g_i,8-g_i]$. Any interior minimizer is a real root of the derivative, so comparing the endpoints and all feasible real stationary points solves this scalar subproblem. The search also evaluates $e=0$. With $n=1$ both variances vanish, leaving the quadratic mean term.

For main-text Eq.~\mainequationref{eq:response}, let $X$ have rows $a_t^\top$, $W=\operatorname{diag}(w_{qt})$ and $\rho_t=h_{it}-h_{i0}$. With $w_{qt}\ge0$ and $\lambda>0$, the Hessian $2(X^\top WX+\lambda I)$ has quadratic form at least $2\lambda\|v\|_2^2>0$ for $v\ne0$. Thus $(X^\top WX+\lambda I)\widehat\beta_q=X^\top W\rho$ has a unique solution~\cite{hoerl1970ridge}. The fit guides proposal selection. Achievable changes under anatomical and deformation constraints are assessed on rendered candidates within the finite search budget.

\subsection{Variance Change and Moment Matching}
\label{app:variance}
For $n\ge2$, let $e_i=g_i-h_{i0}$ have class mean $\bar e$. Squaring $g_i-\mu(g)=(h_{i0}-\mu_0)+(e_i-\bar e)$ and averaging with weights $1/n$ gives main-text Eq.~\mainequationref{eq:change}. The covariance is the average product of these centered terms.

\begin{proposition}
\phantomsection
\label{prop:variance-bound}
With $\sigma_e=\sqrt{\operatorname{Var}_y(e_i)}$,
\begin{equation}
 \label{eq:app-variance-bound}
 |\sqrt{V(g)}-\sqrt{V_0}|\le\sigma_e .
\end{equation}
If $V_0>0$ and $\delta\ge0$, attaining $V(g)\ge(1+\delta)V_0$ requires $\sigma_e\ge(\sqrt{1+\delta}-1)\sqrt{V_0}$.
\end{proposition}
\begin{IEEEproof}
Cauchy--Schwarz bounds the absolute covariance in main-text Eq.~\mainequationref{eq:change} by $\sqrt{V_0}\sigma_e$. Hence
\begin{equation*}
 (\sqrt{V_0}-\sigma_e)^2\le V(g)\le
 (\sqrt{V_0}+\sigma_e)^2 .
\end{equation*}
Taking square roots gives Eq.~\eqref{eq:app-variance-bound}, from which the necessary condition follows.
\end{IEEEproof}
At fixed source mean $\mu(g)=\mu_0$, $g_i^2\le8g_i$ gives $V(g)\le\mu_0(8-\mu_0)$~\cite{bhatia2000variance}.

On the original registered grid, the descriptor in main-text Eq.~\mainequationref{eq:slice-patient} has mixture moments for the $1{:}1$ original and selected training pairs
\begin{equation*}
 \begin{aligned}
 \mu_{\mathrm{mix}}&=(\mu_0+\mu)/2,\\
 V_{\mathrm{mix}}&=(V_0+V)/2+(\mu-\mu_0)^2/4 .
 \end{aligned}
\end{equation*}
The raw second moment averages $V_0+\mu_0^2$ and $V+\mu^2$. Subtracting $\mu_{\mathrm{mix}}^2$ yields the formula. At the target $\mu=\mu_0$ and $V=(1+\delta)V_0$ with $V_0>0$, the mixture's relative variance gain is $\delta/2$. These moments use the prespecified patient descriptor computed before classifier preprocessing.

The two equally weighted groups $(3,3,5,5)$ and $(4-\sqrt 2,4,4,4+\sqrt 2)$ have mean $4$ and variance $1$ with different empirical distributions. Within a grade, equality of the joint distributions of image, lesion mask and original intensity window would give the same distribution of $h$ under main-text Eq.~\mainequationref{eq:slice-patient}. A target $\delta>0$ with $V_0>0$ seeks to change this variance. Distributional agreement and preservation of histological grade require evidence beyond the descriptor moments.

Assigning mass $1/n$ to each within-patient pair couples the original and selected empirical descriptor distributions $P_0,P_g$. The plan's cost bounds their Wasserstein distance~\cite{villani2009transport}, $W_1(P_0,P_g)\le n^{-1}\sum_i |g_i-h_{i0}|$ in bits. Main-text Eq.~\mainequationref{eq:mom} targets the moments of this scalar descriptor.

For a validated imaging decision $f\ge\tau$, if $|f'-f|<|f-\tau|$, then $f-\tau$ and $f'-\tau$ have the same sign and give the same decision. Applying this argument to the WHO grading endpoint would require an independently validated T2 grading criterion.

\subsection{Paired Patient-Level Grading Evaluation}
\label{app:grading}
On held-out originals (Sec.~\ref*{main-sec:design} of the main manuscript), grade recall is the mean of the patient correctness indicators against recorded grade. The macro recall difference equals the within-grade mean of paired indicator differences averaged with equal grade weights, by linearity. For the precision of this contrast~\cite{tejani2024claim}, the bootstrap resamples patients with replacement within recorded grade, keeping both methods' predictions together~\cite{efron1979bootstrap}. This estimates test sampling variation conditional on the fitted ensembles and observed grade counts.

\bibliographystyle{IEEEtran}
\bibliography{references}